# Training-free, target-annotation-free, zero-shot whole-heart segmentation across MRI views, datasets and centres using one anatomical library

Jie Cao[1,5], Xiaoke Hao[1,5], Ke Lv[2], Weipeng Liu[1],
Wenxue Zhang[3*], Yuanquan Wang[1*] and Shoujun Zhou[4*]

[1] School of Artificial Intelligence, Hebei University of Technology, Tianjin 300401, China.
[2] School of Engineering Science, University of Chinese Academy of Sciences, Beijing 101408, China.
[3] Tianjin Medical University General Hospital, Tianjin 300052, China.
[4] Shenzhen Institutes of Advanced Technology, Chinese Academy of Sciences, Shenzhen 518055, China.
[5] Jie Cao and Xiaoke Hao contributed equally to this work.

[*] **Corresponding authors**
Wenxue Zhang wenxuezhang@tmu.edu.cn
Yuanquan Wang 2015014@hebut.edu.cn
Shoujun Zhou sj.zhou@siat.ac.cn

## Abstract

Automated cardiac MRI segmentation faces three challenges. Networks can lose accuracy across centres or scanners. Extending them to new views or structures often requires retraining. Supervised training depends on expert annotations. Our goal is to segment seven cardiac structures in any imaging plane, on any cardiac MRI dataset and at any centre. We propose a training-free, zero-shot framework for whole-heart segmentation using a library of 46 labelled 3-D MR volumes from CARE 2025. We indexed 228,889 resliced planes using frozen DINOv2 features. For each target image, we retrieve visually similar slices. Frozen SAM 2 uses these slices and their masks as memory to generate an initial segmentation. We estimate the target plane’s position and orientation from the predicted masks. We then reslice the library hearts to match this plane and refine the segmentation. Our method outperformed the best training-free baseline by 23–31 Dice points on short-axis images from five datasets. On long-axis images from two datasets, refinement improved mean Dice by 4.4–6.7 points over the initial SAM 2 segmentation. On held-out CARE 2025 hearts, mean Dice was 0.801 across five standard views when we supplied the view class. Our method required no additional training, target annotations or manual prompts.

# Introduction

Accurate segmentation of cardiac magnetic resonance (CMR) images is essential for measuring ventricular volumes and myocardial mass [1, 2]. When training and test images come from the same source, supervised networks can delineate the left ventricle (LV), right ventricle (RV) and myocardium as consistently as human observers [3, 4, 5, 6].

Three challenges limit the wider use of these networks. First, accuracy can fall when scanners or acquisition protocols differ across centres [7, 8, 9]. Second, the same structure can have markedly different shapes across imaging planes (Supplementary Fig. 1). Extending a model to a new view or structure often requires additional annotations and retraining. Third, preparing training data is labour-intensive because experts must trace contours on many images.

Domain adaptation can improve accuracy at a new centre by updating a model on unlabelled target images [10, 11]. Adapting across views is more difficult because matching image intensities alone cannot account for changes in shape. The Segment Anything Model (SAM) and SAM 2 can segment a structure from a user prompt [12, 13]. In-context methods use labelled examples to specify what to segment [14, 15, 16]. In previous studies, a few such examples guided a frozen model [17, 18, 19, 20]. In those on cardiac cine MRI, the examples came from the target dataset [17, 18, 19].

Many CMR segmentation networks build on U-Net [21]. For example, nnU-Net adapts preprocessing, architecture and training to each dataset [5]. In the single-centre ACDC challenge, the best networks closely reproduced expert measurements [4]. A network trained on several thousand UK Biobank participants achieved close agreement with human observers on both short- and long-axis images [3].

The M&Ms challenge tested generalisation across scanners. Teams trained on labelled images from two vendors and tested on images from four. Accuracy fell for the two vendors absent from the labelled training set [7]. Training on data from more centres and vendors reduced this gap [9], as did intensity normalisation and data augmentation [8].

Domain adaptation uses unlabelled images from the new site. SIFA translates images between domains and aligns their features [10]. PnP-AdaNet learns to map target images into the feature space of a network trained on the source images [22]. Tent updates normalisation parameters at test time by minimising prediction entropy [11]. Domain generalisation prepares a model for unseen sites using source data alone. SynthSeg varies the contrast and resolution of images synthesised from label maps [23]. Whole-heart studies have pooled data across sites or varied contrast within labelled regions [24, 25]. Adapting to a new view also requires the model to recognise familiar structures when their outlines and spatial relationships change (Supplementary Fig. 1).

SAM uses points, boxes or masks to identify the object of interest [12]. SAM 2 stores segmented frames in memory, so a prompt on one frame can guide segmentation on later frames [13]. MedSAM and MedSAM2 adapt these models to medical images, volumes and videos [26, 27]. In interactive use, the clinician specifies the target. A box around the LV can enclose both the cavity and the myocardium. A mask distinguishes them by tracing the inner and outer edges of the wall.

A set of labelled examples can define a segmentation task. UniverSeg learns across medical datasets to segment a new image from such a support set [14]. Tyche produces several plausible masks when the task is ambiguous [28]. One-Prompt uses a single annotated template [29], whereas Iris encodes the examples once and reuses them across a volume [16]. MultiverSeg combines a growing support set with interactive prompts, reducing the effort needed for subsequent images [15]. Related work on natural images treats segmentation as an image completion task guided by examples [30, 31].

Labelled examples can also guide a frozen model. PerSAM matches features between a reference image and a new image to generate point prompts for SAM [32]. Matcher uses DINOv2 patch correspondences for this purpose [33]. In medical imaging, RAP registers a retrieved mask to the target image and derives boxes and points from it [34]. MAUP selects positive and negative points from similarity maps [35]. On ACDC, point or box prompts yielded a myocardial Dice score below 0.5 [18].

SAM 2 can retain the entire reference mask in memory. Zhao et al. [17] retrieve similar labelled slices with DINOv2 and present them to SAM 2 as earlier video frames. FATE-SAM also uses the prediction on a neighbouring slice [18]. Other methods generate variants of a labelled volume [19] or use reverse propagation to prompt SAM 2 [20]. These methods can avoid fine-tuning. In the cardiac studies, however, the examples still came from the target dataset. If the available examples cover only short-axis slices, retrieval alone cannot supply a labelled long-axis view.

A cardiac atlas pairs a reference image with anatomical labels. Multi-atlas methods register several atlases to a target image and combine the transferred labels [36]. Researchers have applied this approach to cardiac MRI [37] and to whole-heart MRI using atlases from different modalities [38]. Each new case typically requires several non-rigid registrations. Aligning a 3-D volume with a sparse stack of thick cine slices is particularly difficult when the acquisitions differ in contrast.

Three-dimensional labels can also provide training data. The MM-WHS challenge released CT and MR volumes with annotations for seven cardiac structures [39]. Larger collections of labelled volumes have enabled systems such as TotalSegmentator to segment many structures in CT and MRI [40, 41]. In cardiac MRI, researchers have also studied how well models trained on whole-heart volumes generalise to cine images [25].

AtlasSegFM uses a registered atlas as context for a foundation model [42]. In that study, the atlas and target were 3-D scans from the same dataset in a standard orientation. For a 2-D cine image from a new centre, we use the initial segmentation to estimate the imaging plane. We then reslice the labelled 3-D hearts at that plane and use the resulting images and masks to guide frozen SAM 2. As the segmentation improves, we can update the plane estimate and reslice the same hearts again.

We propose a training-free, zero-shot method for whole-heart CMR segmentation. We reuse public three-dimensional (3-D) MR volumes in which experts have labelled seven cardiac structures [38, 39]. Reslicing a volume and its labels along any plane gives us a reference image and its mask. We call this pair an exemplar.

We use the same library of labelled hearts across centres and views. For each target image, we adapt the exemplars while keeping the model weights fixed. We need no target annotations or manual prompts. Our three main contributions are as follows.

- We define an anatomical coordinate system for each of 46 labelled hearts. Using frozen DINOv2 features, we index 228,889 planes and retrieve visually similar exemplars for each target image.

- SAM 2 uses these exemplars to produce initial masks. From the masks, we estimate the position and orientation of the target plane relative to the heart (its pose). We then reslice the library hearts at that pose and refine the segmentation with the new exemplars.
- We segment the atria and great vessels alongside the ventricles and myocardium. These additional structures help identify where the ventricles end. We reuse the library throughout the cardiac cycle.

We evaluated standard and randomly oriented planes in held-out CARE 2025 hearts. Across five standard views, mean Dice was 0.801 when we supplied the view class. We also evaluated short-axis images from five public datasets and long-axis images from two of them (Table 1). At end-diastole, our method exceeded the best training-free baseline by 23–31 short-axis Dice points on all five datasets and nnU-Net trained on the same library by 6–17 points on four.

# Results

## Workflow

Our workflow starts with a library of labelled hearts (Fig. 1). We define a coordinate frame for each heart and reslice the MR volume and its labels along the same planes (Fig. 2a–e). We build the index once, sampling 200 directions per heart to obtain 228,889 planes across the 46 hearts (Fig. 2f). For each new short-axis slice, frozen SAM 2 uses the retrieved images and masks to segment seven structures. From these coarse masks, we estimate the pose of each slice and reslice the library hearts to match it. SAM 2 then refines the segmentation using the new exemplars. We repeat pose estimation and refinement for a total of three rounds.

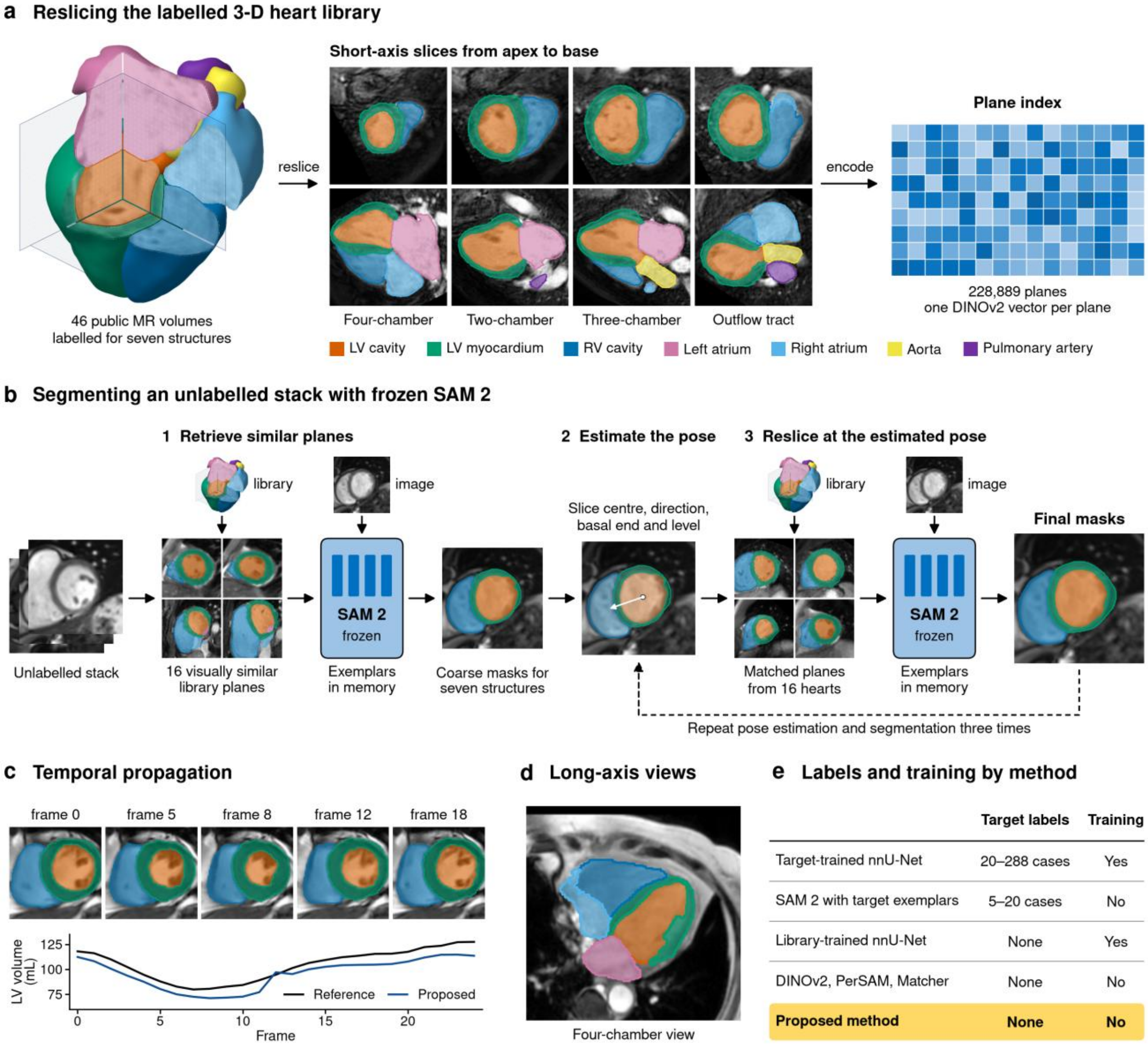

| | Target labels | Training |
| --- | --- | --- |
| Target-trained nnU-Net | 20–288 cases | Yes |
| SAM 2 with target exemplars | 5–20 cases | No |
| Library-trained nnU-Net | None | Yes |
| DINOv2, PerSAM, Matcher | None | No |
| **Proposed method** | **None** | **No** |

**Fig. 1.** Overview of the method. (a) We index planes from 46 hearts with labels for seven structures. Each heart can be resliced in any plane. (b) Frozen SAM 2 uses retrieved exemplars to segment a short-axis stack. The masks provide the centre, in-plane direction, basal end and level of each slice. We reslice the library at the estimated pose and segment the stack again. We perform three rounds of pose estimation and refinement. (c) We propagate the masks from end-diastole through the cardiac cycle. The curve shows LV volume. (d) The same library supplies long-axis exemplars. (e) Target labels and training required by each method.

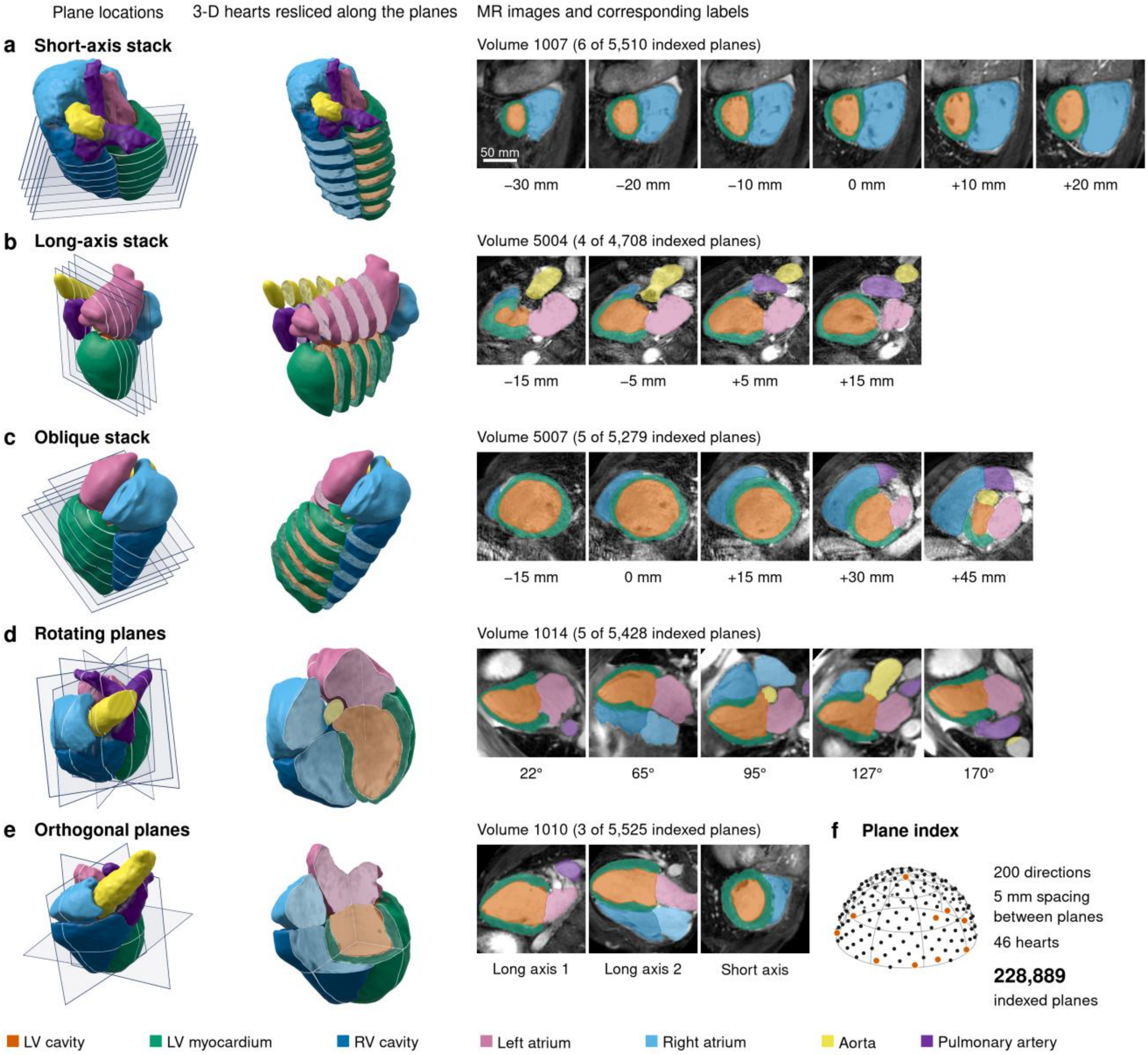

**Fig. 2.** Labelled exemplars obtained by reslicing the library. The figure shows five library volumes, each resliced using a different family of planes. Each plane shown is in the plane index. The left column shows the plane positions on a heart rendered from its 3-D labels. The middle column shows the MR signal on the cut surfaces, and the right column shows the MR image and corresponding label map for each plane. (a) Short-axis stack. (b) Parallel long-axis planes. (c) Oblique stack. In (a–c), the number below each image gives the plane position along the stack normal. (d) Planes rotated about the long axis, with the direction of each plane normal indicated. (e) Three orthogonal planes. (f) The plane index. Dots show the 200 plane directions on a hemisphere. Orange dots indicate the directions used in (a–e). Volume numbers are the case numbers in the public dataset.

## Segmentation accuracy without target labels

At end-diastole, mean Dice without target labels ranged from 0.798 to 0.882 across the five short-axis test sets (Table 2, Fig. 3a). It was 0.882 on the ACDC test set, 0.813 on M&Ms, 0.813 on M&Ms-2, 0.798 on CMR-Multi and 0.837 on MyoPS. On the ACDC development cases, it was 0.879. Mean Dice after retrieval alone ranged from 0.57 to 0.68. The three pose-matched passes increased it by 15–24 points.

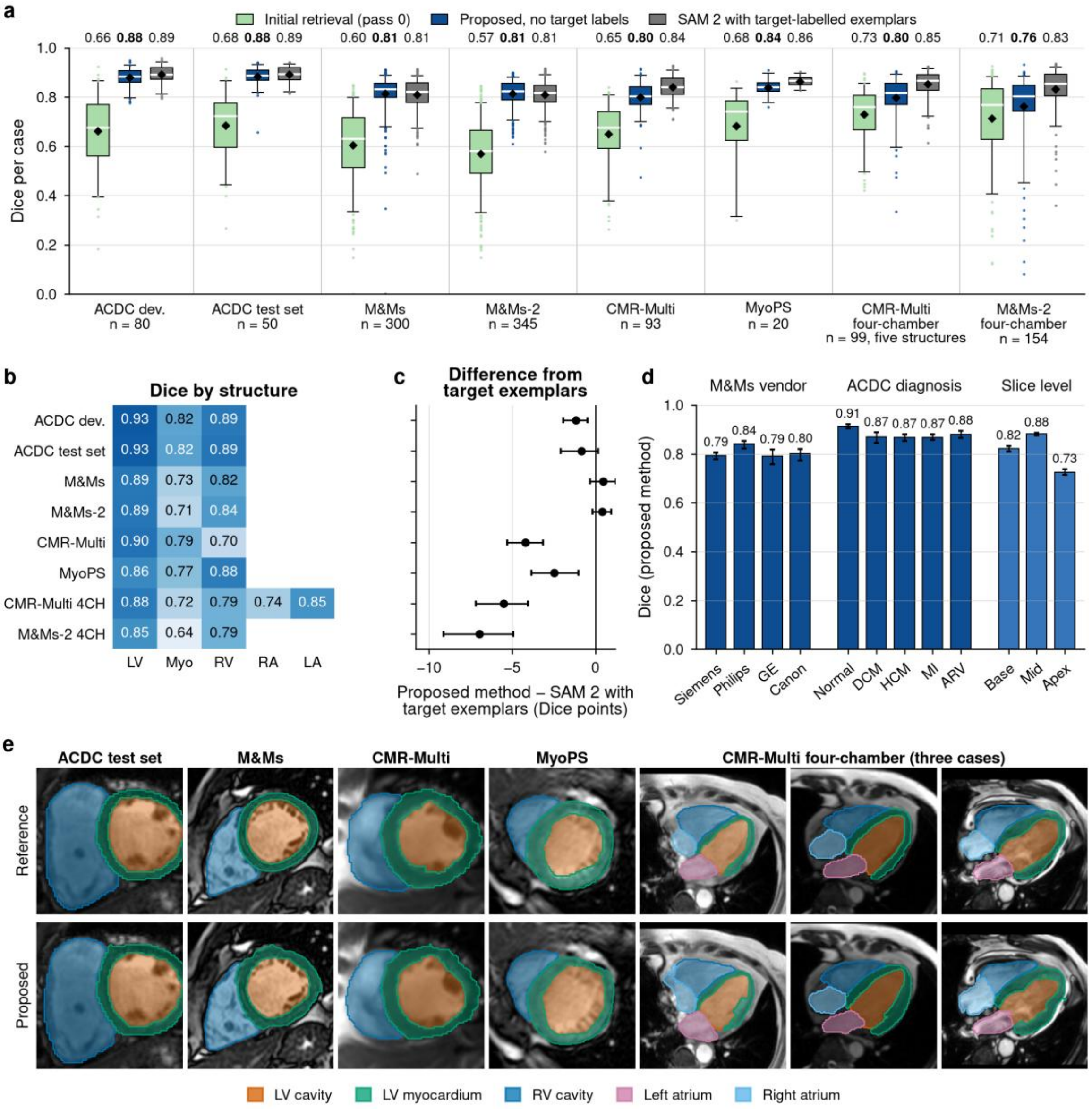

**Fig. 3.** Segmentation accuracy without target labels at end-diastole on five datasets. We used frame 0 for CMR-Multi. (a) Mean Dice per case over the labelled structures. The short-axis data and the four-chamber test images of M&Ms-2 have three labelled structures. The CMR-Multi four-chamber images have five. Boxes show the quartiles, whiskers span the 5th to 95th percentiles, and diamonds and their labels indicate the means. (b) Mean Dice per structure for our method. Empty cells represent structures without reference labels in the dataset. (c) Paired differences between our method and SAM 2 with target-labelled exemplars, in the order of (b), with 95% bootstrap confidence intervals. (d) Dice by scanner vendor in M&Ms, by diagnosis in the ACDC development and test sets, and by slice level in pooled M&Ms, ACDC and CMR-Multi cases. DCM denotes dilated cardiomyopathy, HCM denotes hypertrophic cardiomyopathy, MI denotes myocardial infarction, and ARV denotes abnormal right ventricle. (e) Mid-ventricular slices of the median-Dice cases from the ACDC test set, M&Ms, CMR-Multi and MyoPS, and the CMR-Multi four-chamber cases closest to the median, upper quartile and 90th percentile of Dice. We show the reference and predicted masks for the structures labelled in each dataset.

Short-axis accuracy was close to that of the same frozen model with target-labelled exemplars (Fig. 3c). Our method scored 0.5 points higher on M&Ms and 0.4 points higher on M&Ms-2. It scored 0.8 points lower on the ACDC test set, 2.5 points lower on MyoPS and 4.2 points lower on CMR-Multi. On M&Ms, the 95th-percentile Hausdorff distances for the LV and RV cavities were 10.2 mm and 15.0 mm with our method, compared with 16.1 mm and 23.5 mm with target exemplars. On M&Ms-2, these distances were 10.4 mm and 15.0 mm, compared with 18.7 mm and 25.2 mm (Supplementary Table 1).

On the library stacks, mean ventricular Dice was 0.816 with the estimated pose and 0.826 with the known pose derived from the reference labels, a difference of 1.0 point.

Accuracy varied little across vendors and diagnostic groups (Fig. 3b,d). Mean Dice ranged from 0.79 to 0.84 across the four M&Ms vendors and from 0.80 to 0.85 across the three M&Ms-2 vendors. On ACDC, it ranged from 0.87 to 0.91 across cases with normal hearts, dilated cardiomyopathy, hypertrophic cardiomyopathy, infarction and abnormal right ventricles. The LV cavity had the highest Dice on every dataset except MyoPS, ranging from 0.86 to 0.93 across the short-axis sets. Basal and mid-ventricular slices had higher Dice than apical slices.

**Table 2.** Mean end-diastolic Dice across the LV cavity, RV cavity and LV myocardium. Methods in the upper block use no target labels. Bold indicates the highest score in this block. The lower block uses labelled cine images. We report target-trained nnU-Net results for the four datasets assessed by five-fold cross-validation. Dashes indicate unreported results. Supplementary Table 1 gives Dice by structure, confidence intervals and end-systolic results.

| Method | Target labels | Trained | ACDC dev. | ACDC test | M&Ms | M&Ms-2 | CMR-Multi | MyoPS |
| --- | --- | --- | --- | --- | --- | --- | --- | --- |
| DINOv2 label transfer | None | No | 0.576 | 0.590 | 0.518 | 0.502 | 0.564 | 0.530 |
| PerSAM | None | No | 0.172 | 0.189 | 0.133 | 0.134 | 0.109 | 0.178 |
| Matcher | None | No | 0.238 | 0.238 | 0.178 | 0.196 | 0.202 | 0.224 |
| Initial retrieval (step 1) | None | No | 0.661 | 0.684 | 0.604 | 0.569 | 0.649 | 0.680 |
| Library-trained nnU-Net | None | Yes | 0.805 | 0.811 | 0.751 | 0.688 | 0.626 | **0.842** |
| Proposed method | None | No | **0.879** | **0.882** | **0.813** | **0.813** | **0.798** | 0.837 |
| SAM 2 with target exemplars | 5–20 cases | No | 0.890 | 0.890 | 0.808 | 0.809 | 0.840 | 0.862 |
| Target-trained nnU-Net | 20–288 cases | Yes | – | – | 0.911 | 0.925 | 0.903 | 0.891 |

## Comparison with training-free baselines

Using the same library exemplars, our method outperformed nearest-neighbour label transfer based on DINOv2 features (Table 2). Label transfer achieved a mean Dice of 0.50–0.59. Our retrieval pass used the same exemplars as memory for SAM 2 and achieved a mean Dice of 0.57–0.68, an improvement of 6.7–15.1 points over label transfer. The full method exceeded label transfer by 23.4–31.1 Dice points and scored higher in 885 of 888 cases across the five test sets and the ACDC development set. Label transfer achieved a Dice of 0.64–0.73 for the LV cavity and 0.31–0.41 for the RV cavity. The median predicted RV cavity volume was only 0.35–0.55 times the reference volume.

Dice ranged from 0.11 to 0.19 for PerSAM and from 0.18 to 0.24 for Matcher. Both methods supply point prompts and rely on SAM to determine the extent of each structure. Their masks often extended into neighbouring tissue on cine images. Across evaluation sets, the median combined volume of the three predicted structures was 3.2–5.3 times the reference volume for PerSAM and 2.2–3.0 times for Matcher. The corresponding range for our method was 1.03–1.10. With the same library planes, our first pass using SAM 2 memory outperformed all three training-free baselines on every dataset.

## Comparison with trained nnU-Net models

At end-diastole, our method outperformed nnU-Net trained on the same library without target labels on four of five datasets (Fig. 4a,b). The gains were 7.0 Dice points on the ACDC test set, 6.2 on M&Ms, 12.5 on M&Ms-2 and 17.2 on CMR-Multi. The methods had similar Dice on MyoPS (0.837 and 0.842 for our method and nnU-Net, respectively). Overall, our method had higher Dice in 651 of the 808 end-diastolic test cases. The largest gap was at the apex, where the network achieved 0.45–0.52 and our method achieved 0.65–0.78 (Fig. 4c). On CMR-Multi, 57% of the network’s predictions had Dice below 0.7, compared with 6% for our method (Fig. 4d).

The 46 library hearts provide examples of anatomical variation, while the frozen model interprets the appearance of the cine images. At end-systole, our method achieved a Dice of 0.793 on the ACDC test set, compared with 0.764 for the network. On M&Ms, the scores were 0.708 and 0.720, respectively. The last section of the Results examines this difference.

In five-fold cross-validation, nnU-Net trained on 20–288 labelled subjects per run achieved mean Dice scores of 0.911 on M&Ms, 0.925 on M&Ms-2, 0.903 on CMR-Multi and 0.891 on MyoPS (Table 2). These scores exceeded ours by 9.8, 11.2, 10.5 and 5.3 points, respectively.

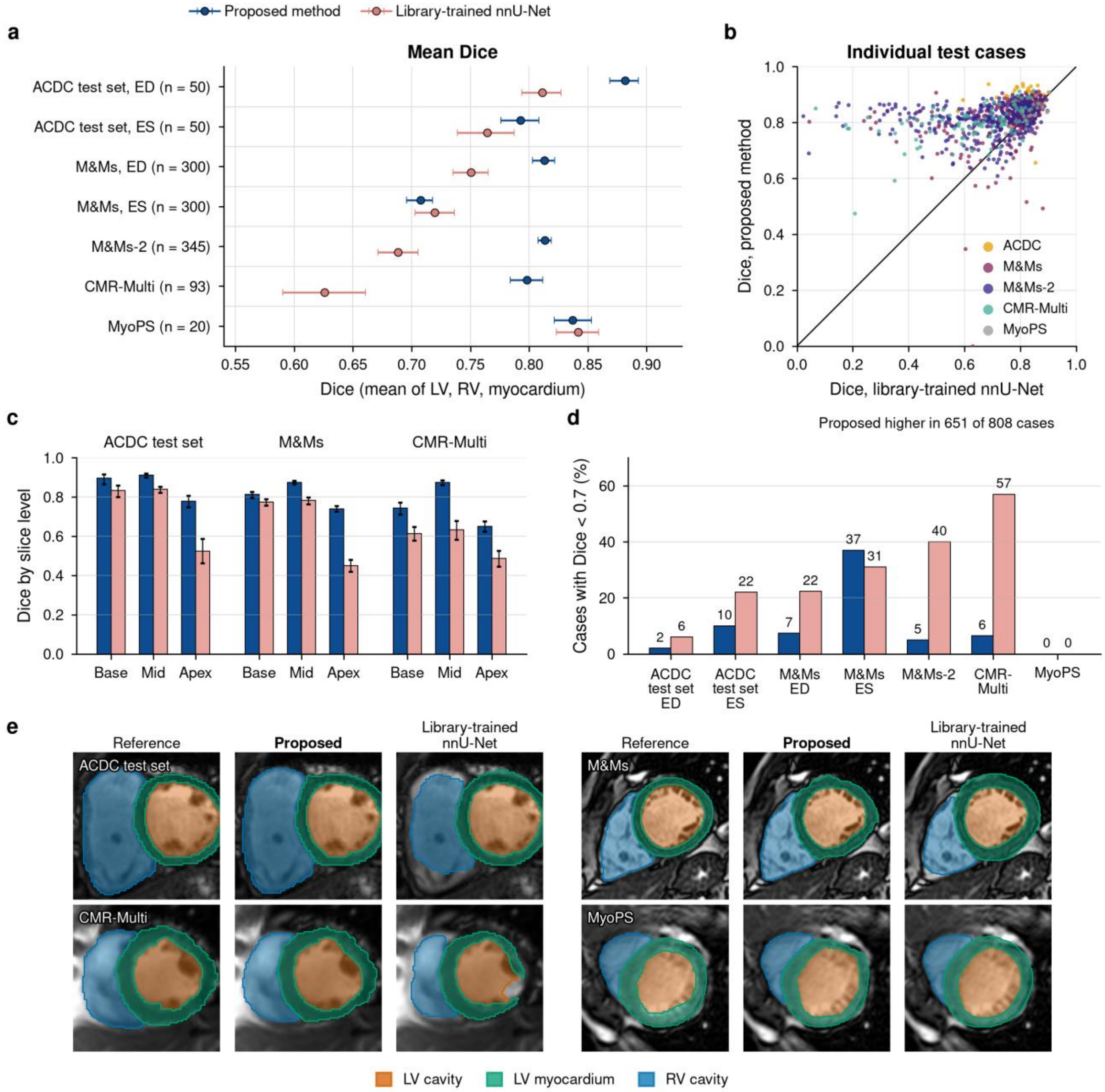

**Fig. 4.** Comparison with nnU-Net trained on short-axis stacks from the same 46 library hearts. (a) Mean Dice with 95% bootstrap confidence intervals at end-diastole (ED) and end-systole (ES). (b) Paired Dice scores for individual test cases at ED. Points above the diagonal favour our method. (c) Dice by slice level at ED. (d) Percentage of cases with Dice below 0.7. (e) Reference and predicted masks on the mid-ventricular slice of the case closest to the median Dice for our method in each of four test sets.

## Qualitative comparison of segmentation masks

Supplementary Fig. 2 shows three cases from each of four short-axis datasets, selected by their position in the Dice distributions (Fig. 3a). The predicted masks agreed most closely with the reference masks on mid-ventricular slices. The structures were small near the apex, and our RV masks extended beyond the reference contours on the most basal CMR-Multi slices.

We used the same case selection rule for M&Ms-2 and for the standard views resliced from library hearts (Supplementary Fig. 3). The figure shows M&Ms-2 short-axis stacks and four-chamber test images, along with single images for the five standard library views. The four-chamber reference masks in M&Ms-2 cover the ventricular structures. The third image for each case also shows the predicted atrial masks, which have no reference labels in this dataset. In the median case, the method segments the septal myocardium but misses the thin lateral wall. The myocardium had the lowest Dice of the labelled structures in these images (0.64, Fig. 3b). The five standard library views have labels for all seven structures, allowing us to evaluate the atria and great vessels as well (see the section on whole-heart structures below).

## Pose estimation and sensitivity to pose errors

The retrieval pass produced coarse masks that were sufficient to estimate the pose (Fig. 5a,b). Across the five short-axis test sets, mean Dice rose from 0.57–0.68 after retrieval to 0.79–0.87 after the first pose-matched pass. It reached 0.80–0.88 after the third pass. The second pass added 0.4–2.0 points, and the third changed Dice by −0.1 to +0.4 points. On the CMR-Multi four-chamber images, the initial pass with standard-view exemplars achieved 0.73. The first pose-matched pass added 6.3 points, and the two subsequent passes changed Dice by less than half a point. Relative to the pose estimated from reference labels, the median error was 1.8°–4.1° for the in-plane direction and 0.7–1.4 mm for the centre (Fig. 5c). The short-axis test sets label only the three ventricular structures and provide no reference for slice level. We measured the error on resliced library stacks, where every slice level is known. The median error was 0.08 of the ventricular length.

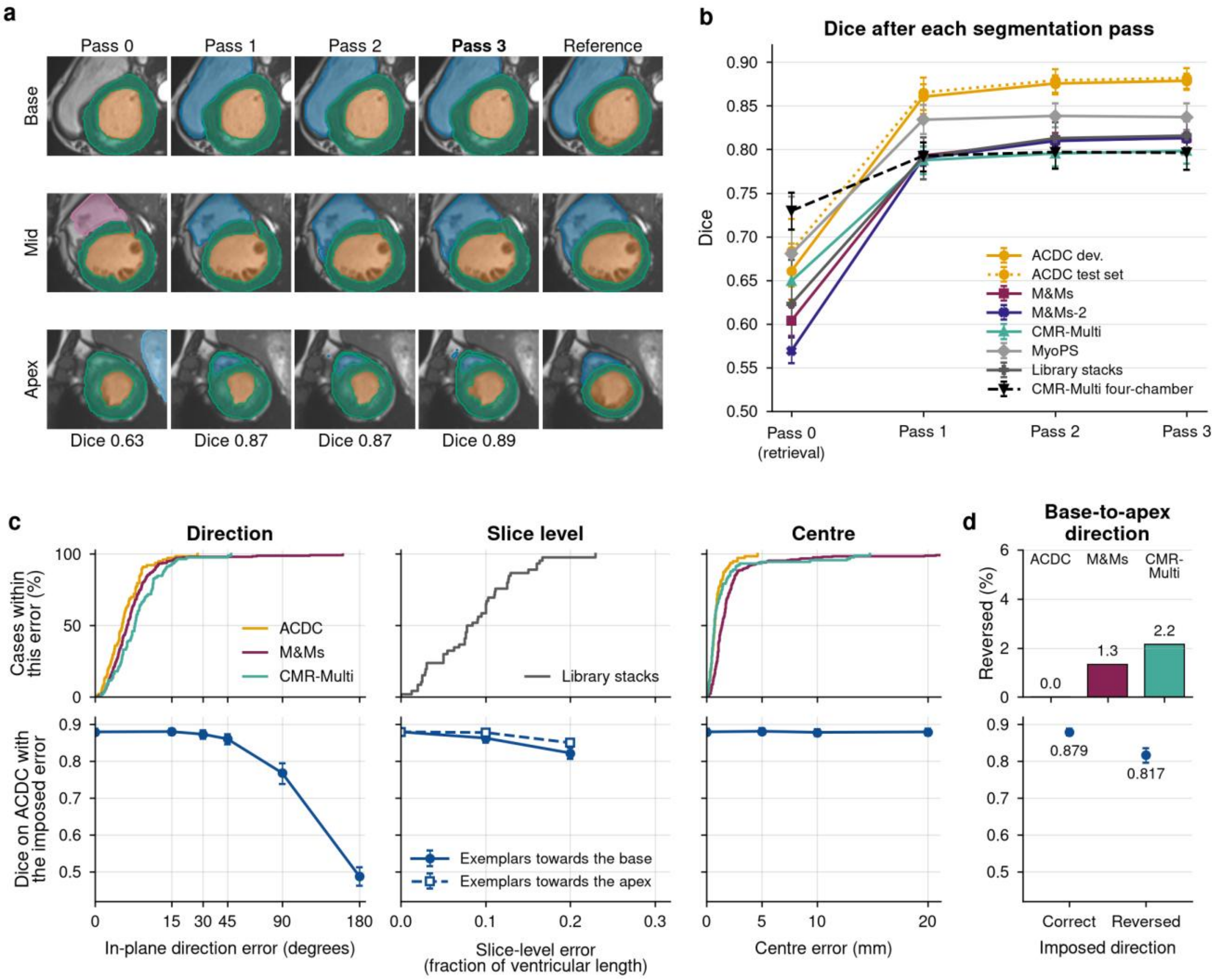

**Fig. 5.** Pose estimation from coarse masks. (a) Masks of an ACDC stack after retrieval (pass 0) and after each of three pose-matched passes, with the Dice score for the case. The masks show all seven structures. (b) Mean Dice after each pass with 95% bootstrap confidence intervals. (c) The top panels show the cumulative proportion of cases by pose error. We compare direction and centre with estimates from the reference labels and evaluate slice level on library stacks with known levels. The bottom panels show ACDC Dice after a single pose-matched pass from the final masks, with known shifts applied to the estimated pose. (d) The top panel shows the proportion of cases with a reversed base-to-apex direction. The bottom panel shows ACDC Dice after deliberately reversing that direction.

Dice was more sensitive to errors in slice level than to moderate errors in direction or centre (Fig. 5c,d). We used the final ACDC masks to initialise a pose-matched pass and perturbed the estimated pose by known amounts. A 30° direction error reduced Dice by 0.6 points, and a 20 mm centre error reduced it by less than 0.1 points. Shifting the estimated level by one tenth of the ventricular length reduced Dice by 0.2 points when the shift was towards the apex and by 1.7 points when it was towards the base. At twice that shift, the reductions were 3.0 and 5.7 points, respectively. A direction error of 90° reduced Dice by 11.1 points, and reversing the base-to-apex direction reduced it by 6.2 points. Across datasets, 90% of the automatically estimated poses were within 13° and 3.3 mm of their reference direction and centre. The estimated base-to-apex direction was reversed in 0 of 80 ACDC cases, 4 of 300 M&Ms cases and 2 of 93 CMR-Multi cases.

## Ablation and sensitivity analyses

Accuracy changed little across a wide range of settings (Supplementary Table 2, Fig. 6a–d). To isolate the effect of each exemplar setting, we ran one pose-matched pass from the final masks and used the same starting pose for all settings. The default setting gave a Dice of 0.879 on ACDC and 0.820 on the M&Ms subset. We tested between three and 32 exemplars. For each $k$, we resliced $\lfloor k/3 \rfloor$ exemplars at each adjacent level and the rest at the estimated level. With $k = 3$, each level supplied one exemplar. Eight exemplars reduced Dice by 0.2 points on both datasets and reduced processing time from 2.1 to 1.2 s per slice. Six exemplars reduced Dice by 0.7 points and took 0.9 s per slice. Three reduced Dice by 2.0 points and took 0.5 s per slice. With 32 exemplars, Dice stayed the same and processing time increased to 4.9 s per slice.

Mean Dice with 20 library hearts was within 0.3 points of the score with all 46 hearts. A 10-heart library scored 1.1 points lower on ACDC and 0.6 points lower on M&Ms. A five-heart library scored 2.1 and 1.5 points lower, respectively. The tiny SAM 2 model scored 1.5 and 2.1 points below the large model, while the small and base+ models scored 0.3–0.8 points lower. With 16 exemplars, these smaller models took 1.5–1.7 s per slice. Halving the number of exemplars saved more time and incurred a smaller loss in Dice than using a smaller model (Fig. 6d). Random selection of library hearts gave nearly the same Dice as selection by feature similarity, with changes of −0.1 points on ACDC and +0.1 points on M&Ms.

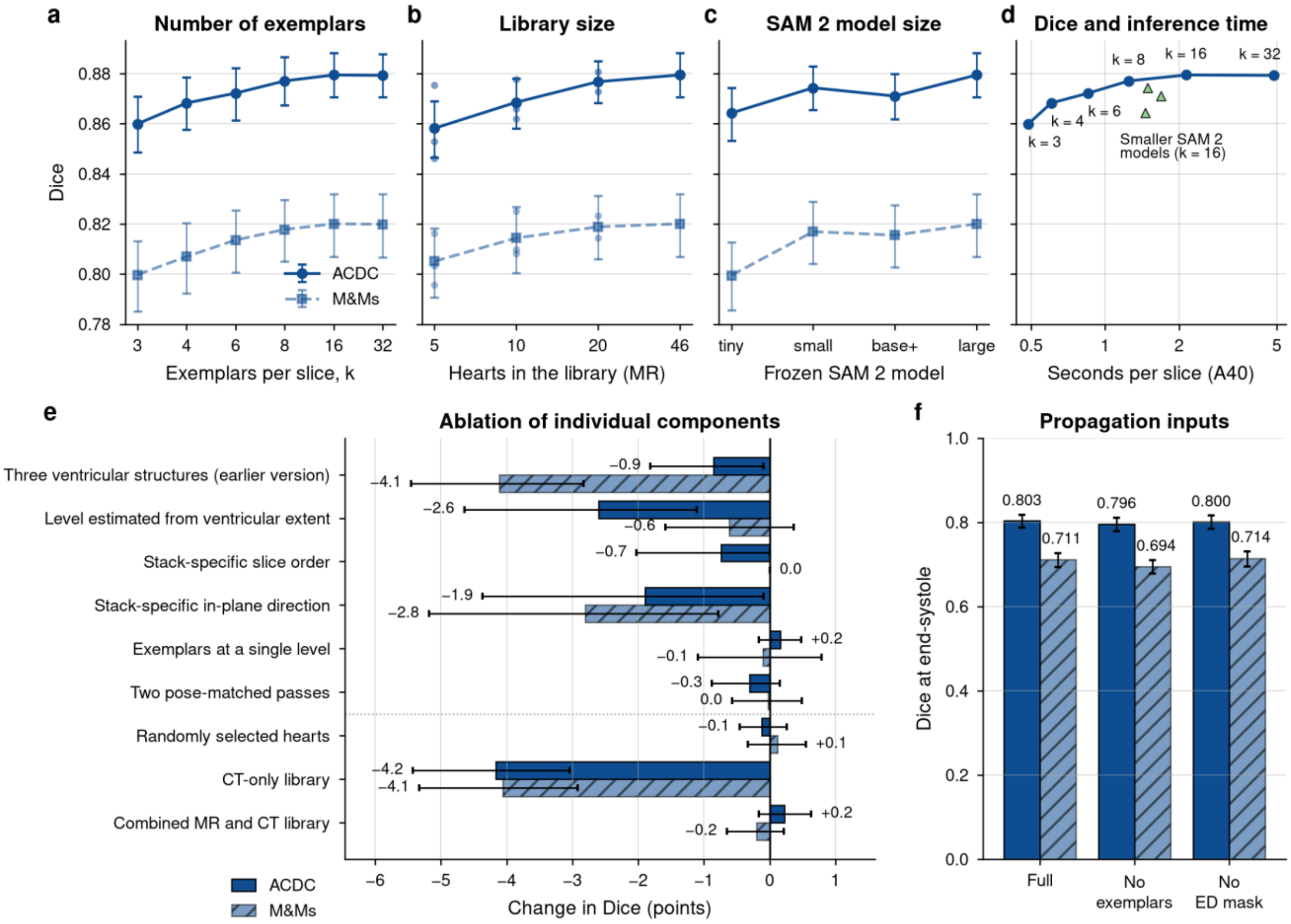

**Fig. 6.** Ablation and sensitivity analyses at end-diastole in 80 ACDC development cases and 80 M&Ms cases. (a–c) Effect of varying the number of exemplars per slice, the number of library hearts and the SAM 2 model size in one pose-matched pass from the final masks. Faint points represent individual random subsets of library hearts. (d) Dice versus time per slice for ACDC. We measured processing times in a single run on one GPU with ten cases per setting. (e) Paired Dice changes after removing or replacing one component. The upper six rows use the complete procedure, and the lower three use a single pass from the final masks. (f) End-systolic Dice after removing either of the two inputs to temporal propagation. Error bars show 95% bootstrap confidence intervals.

The components with the largest effects included segmenting all seven structures, estimating slice levels by label agreement and sharing the in-plane direction across each dataset (Fig. 6e, Supplementary Table 2). We removed or replaced one component at a time. An earlier version segmented only the three ventricular structures and estimated slice levels from their extent. It scored 0.9 points lower on ACDC and 4.1 points lower on M&Ms. On M&Ms slices without reference labels, the earlier version predicted about twice as many ventricular pixels as the full method (5,700 versus 2,700 per case).

With all seven structures retained, estimating slice level from ventricular extent reduced Dice by 2.6 points on ACDC and 0.6 points on M&Ms. The bootstrap confidence interval for the M&Ms difference included zero. Estimating the in-plane direction separately for each stack reduced Dice by 1.9 points on ACDC and 2.8 points on M&Ms. Estimating the slice order separately reduced Dice by 0.7 points on ACDC, where the method reversed three stacks. On M&Ms, the direction estimated for each of the 80 stacks agreed with the vote, so the masks stayed the same. Using exemplars at one level or omitting the third pass changed Dice by at most 0.3 points, with bootstrap confidence intervals that included zero.

With library exemplars and the final end-diastolic masks as inputs to propagation, end-systolic Dice was 0.803 on ACDC and 0.711 on the M&Ms subset. It was 0.796 and 0.694 without the exemplars, and 0.800 and 0.714 without the end-diastolic masks (Fig. 6f).

## Temporal propagation and clinical measurements

Temporal propagation produced masks throughout the cardiac cycle (Fig. 7a,b). In a subset of 30 CMR-Multi test cases (every third case), we averaged Dice across frames within each case (795 frames in total). The mean was 0.791, compared with 0.814 on the first frame. Dice reached a minimum of 0.76 during systole. The LV ejection fraction derived from the predicted volume curves had a bias of +1.8 percentage points and a correlation of 0.95 with the reference (Fig. 7c,d).

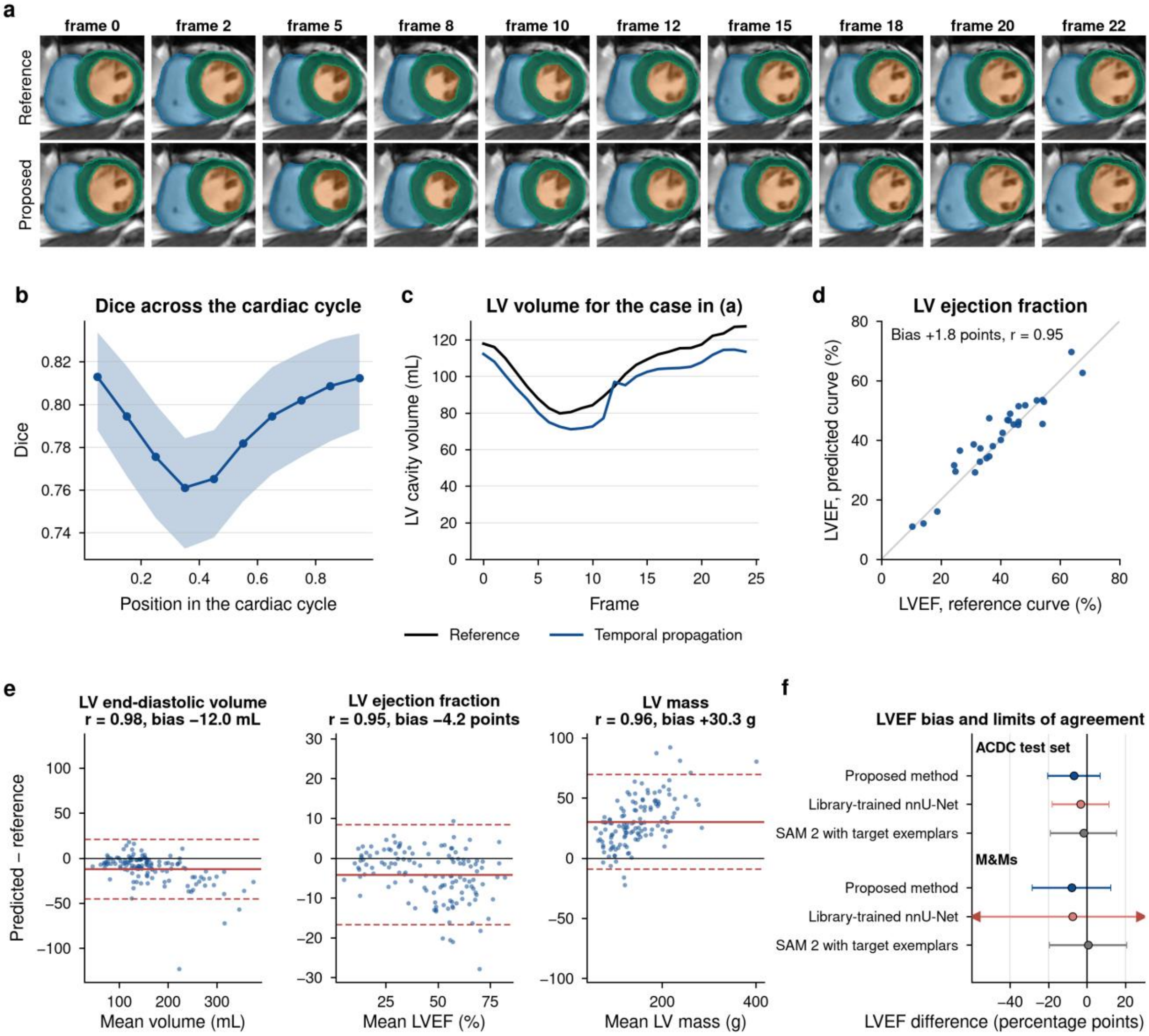

**Fig. 7.** Segmentation through the cardiac cycle and the resulting clinical indices. (a) A mid-ventricular slice from a CMR-Multi case over the cycle. (b) Dice over the cycle for 30 cases and 795 frames, with 95% bootstrap confidence intervals. (c) LV volume over time for the case in (a). (d) LV ejection fraction (LVEF) derived from the predicted and reference volume curves. (e) Bland–Altman plots for 130 ACDC cases. Solid lines show the bias, and dashed lines show the 95% limits of agreement. (f) LVEF bias and 95% limits of agreement for each method. Arrows mark limits outside the plotted range (Supplementary Table 4).

LV volumes and ejection fraction derived from the predicted masks correlated strongly with the reference measurements (Supplementary Table 3, Fig. 7e). Across 130 ACDC cases, the correlations were 0.98 for LV end-diastolic volume and 0.95 for LV ejection fraction. The corresponding biases were −12 mL and −4.2 percentage points. The correlation between predicted and reference LV mass was 0.96. We overestimated LV mass by 30 g on average, consistent with the annotation convention discussed in the last section of the Results. On M&Ms, where stacks extend beyond the ventricles, LV end-diastolic volume had a correlation of 0.96 and a bias of −7 mL. The LV ejection fraction bias was −8.0 percentage points.

Indices that depend on the end-systolic RV volume showed weaker agreement (Supplementary Table 4, Fig. 7f).

## Evaluation of whole-heart structures and long-axis views

We first assessed segmentation independently of pose estimation (Fig. 8). For each of ten held-out CARE 2025 hearts, we sampled five standard planes and 20 randomly oriented planes. We used the known position and orientation of each plane to reslice other hearts in their own coordinate frames. We obtained 16 matching exemplars for 249 of the 250 planes, including all 50 standard planes and 199 random planes. Mean Dice was 0.74 after averaging over the structures present in each plane and then over planes. In the standard views, Dice was 0.91 for the LV cavity and 0.89 for the left atrium. The aorta and pulmonary artery had the lowest Dice scores (Fig. 8a,b). Tilting the exemplar planes by 10° or shifting them by 5 mm reduced Dice by less than 2 points (Fig. 8c).

We next estimated the pose automatically for each of the 46 short-axis stacks resliced from the library. For each stack, the other 45 hearts supplied the exemplars. The mean Dice across seven structures was 0.74. It was 0.90 for the LV cavity, 0.78 for the RV cavity, 0.76 for the myocardium, 0.65 for the left atrium, 0.74 for the right atrium, 0.72 for the aorta and 0.62 for the pulmonary artery. The stacks and library share the same type of acquisition, so this test isolates the effect of exemplar placement from changes in image appearance.

We also evaluated all seven structures on single images from five standard views, using the view class as input (Fig. 8g, Supplementary Fig. 3c). In five-fold cross-validation, we assessed each view separately and drew exemplars from the other four folds. Mean Dice across the structures in each image was 0.87, 0.83, 0.73, 0.76 and 0.81 for the short-axis, four-chamber, two-chamber, three-chamber and outflow-tract views, respectively. When we supplied the exact plane coordinates, the scores were 0.86, 0.84, 0.74, 0.80 and 0.79, respectively. Across all five views, the method achieved a mean Dice of 0.801, which was 0.5 points below the result with the known plane. Dice by structure was 0.93 for the LV cavity, 0.79 for the RV cavity, 0.77 for the myocardium, 0.88 for the left atrium, 0.75 for the right atrium, 0.71 for the aorta and 0.64 for the pulmonary artery.

For the two-, three- and four-chamber views, the pose-matched passes improved ventricular Dice by 0.3–2.4 points over the first pass. In the four-chamber view, right atrial Dice decreased from 0.90 to 0.80 because the 192 mm crop centred on the LV excludes part of the right atrium and great vessels. When we inferred the view class by voting, the method correctly identified the short-axis, four-chamber, three-chamber and outflow-tract views. It classified the two-chamber images as three-chamber views, with 15 votes for the three-chamber class and 14 each for the two-chamber and four-chamber classes. This reduced the two-chamber Dice from 0.73 to 0.61.

A CT-only library reduced Dice by 4.2 points on ACDC and 4.1 points on M&Ms (Fig. 8e). The largest decrease occurred in the myocardium, from 0.82 to 0.73 on ACDC and from 0.73 to 0.63 on M&Ms. Dice fell by 2.0–2.7 points for the LV cavity and by less than one point for the RV cavity. Adding CT volumes to the MR library changed Dice by +0.2 and −0.2 points, respectively.

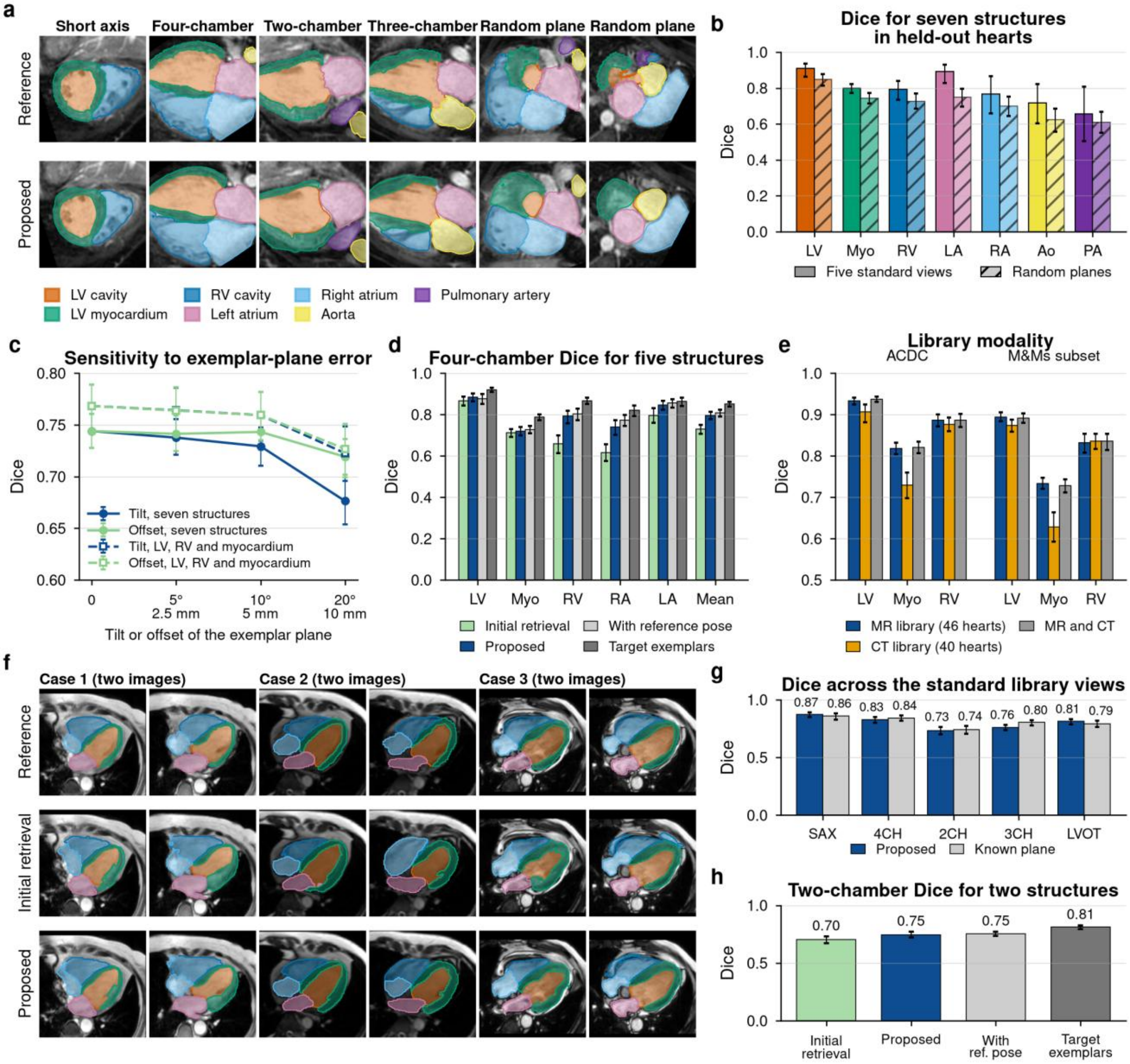

**Fig. 8.** Whole-heart structures, long-axis views and the effect of library modality. (a) Standard and random planes from a held-out heart segmented with exemplars from 16 other library hearts. (b) Dice by structure on the 249 planes with 16 matching exemplars. (c) Dice after tilting or shifting exemplar planes relative to the query plane. (d) Four-chamber CMR-Multi cine images with five labelled structures. (e) Short-axis Dice by structure using an MR library, a CT library or both. (f) Five-structure masks for three four-chamber cases after retrieval from the standard-view library and after the final pass. The cases are closest to the median, upper quartile and 90th percentile of Dice. (g) Mean Dice across the structures in single images of the five standard library views. Each heart was segmented using the other four folds, with both estimated and known planes. SAX denotes short axis. 4CH, 2CH and 3CH denote the four-, two- and three-chamber views, respectively. LVOT denotes the LV outflow tract. (h) Two-chamber CMR-Multi cine images. Error bars show 95% bootstrap confidence intervals.

On CMR-Multi four-chamber images, mean Dice was 0.796 across five labelled structures (Fig. 8d,f). The first pass with standard-view exemplars achieved 0.73, and the pose-matched passes added 6.7 points. Mean Dice was 1.1 points lower than with the reference pose and 5.5 points lower than with target-labelled exemplars. When given the two-chamber view class, the method achieved a mean Dice of 0.746 across the LV cavity and myocardium (Fig. 8h). This score was 0.7 points lower than with the reference pose and 6.6 points lower than with target-labelled exemplars. In cross-validation, view-specific nnU-Net models achieved 0.888 on four-chamber images and 0.875 on two-chamber images, exceeding our scores by 9.2 and 12.9 points, respectively.

The two-chamber images were stored in two different array orientations. The voting procedure selected the coordinate frame defined by the file headers for these images and the array frame for the four-chamber images. When we inferred the view class, the vote identified the four-chamber images correctly and classified the two-chamber images as three-chamber views. Both the two-chamber and three-chamber views show the LV cavity and myocardium. With the inferred class, two-chamber Dice was 0.731.

With the fixed rules, the method achieved a Dice of 0.761 on the M&Ms-2 four-chamber test set in a single evaluation (Fig. 3a, Supplementary Fig. 3b). The first pass achieved 0.71. Mean Dice was 1.3 points lower than with the reference pose and 7.0 points lower than with target-labelled exemplars. The network trained on the four-chamber labels of 200 development subjects achieved 0.922 on the same test cases, which was 16.1 points higher than our method. Our method achieved 0.786 on the 191 development subjects. The test subset contained a higher proportion of Siemens images (82% versus 46%). Within each vendor, Dice was at least as high on the test subset as on the development subset. For Siemens, it was 0.744 on both. On both subsets, the method selected the coordinate frame defined by the file headers, estimated the same dataset-level pose and correctly identified the four-chamber view by voting.

## Slices beyond the ventricles, quality control and sources of error

Segmenting all seven structures helps identify slices beyond the ventricles (Supplementary Fig. 4a–c). Cine stacks often extend beyond the base, and a ventricular-only method can predict ventricles on these slices. In Supplementary Fig. 4a, frozen SAM 2 with target-labelled exemplars predicts ventricles on all three slices beyond the base. Our method retains an LV mask on the first of these slices and assigns the remaining anatomy to the atria and great vessels. The library stacks provide reference labels for all structures at each slice level. An earlier version segmented only the three ventricular structures and estimated the level from their extent. It predicted ventricular masks on 77% of slices without ventricles. When we segmented all seven structures, this proportion fell to 27%. The number of predicted ventricular pixels on these slices fell from 1,900 to 200 per case, and ventricular Dice increased from 0.749 to 0.816.

At end-diastole, M&Ms stacks contain an average of 2.5 slices per case without reference labels. On these slices, our method predicted 2,200 ventricular pixels per case. The same frozen model predicted 4,400 when given target exemplars with labels only for the ventricular structures. Across all slices, the two methods had similar Dice on M&Ms. On labelled slices, the reference configuration scored 1.6 points higher.

We used SAM 2 mask scores to identify potentially poor segmentations without reference labels at inference (Supplementary Fig. 4f–h). For detecting cases with a Dice below 0.7, the area under the receiver operating characteristic curve was 0.82 on M&Ms and 0.84 across ACDC, M&Ms, CMR-Multi and MyoPS. Excluding the 20% of cases with the lowest quality scores increased the mean Dice of the remaining cases from 0.879 to 0.885 on the ACDC development set and from 0.813 to 0.828 on M&Ms. The quality score can therefore help sites prioritise cases for review.

Basal motion at end-systole and differences in wall thickness annotations explain most of the remaining error (Supplementary Fig. 4b–e). During systole, the base moves towards the apex. A basal slice that shows a ventricle at end-diastole may therefore show an atrium at end-systole. Temporal propagation can leave part of the ventricular mask on that slice. At end-systole on M&Ms, the method achieved a Dice of 0.785 across slices with reference labels, compared with 0.734 for the library-trained network. Across all slices, our method achieved 0.708.

Median wall thickness was 9.7 mm in the library masks. In the reference masks, it was 7.7 mm for ACDC, 7.4 mm for M&Ms and 10.2 mm for CMR-Multi. The predicted wall was 1.6–1.8 mm thicker than the reference on ACDC and M&Ms, and the wall thickness estimates for CMR-Multi showed no bias.

## Discussion

A small public library of labelled 3-D hearts can support segmentation of new datasets without target annotations. We used the same 46 MR volumes and frozen models to segment images from five datasets spanning different centres and scanner vendors. On short-axis images, our Dice ranged from 4.2 points below to 0.5 points above that of the same frozen model using target-labelled exemplars. The same library also supported long-axis segmentation and propagation across the cardiac cycle. On held-out hearts, we evaluated all seven structures.

The library supplies anatomical context, and the frozen model interprets image appearance. SAM 2 learnt to recognise boundaries during pretraining on a large collection of images and videos [13]. Each plane resliced from the library shows where the structures lie relative to one another. This division helps explain three findings. First, 20 hearts were nearly as effective as 46, and reducing the library to ten hearts decreased Dice by about one point. Exemplars supply anatomical context without having to train a model to recognise cine contrast. Second, nnU-Net trained on the same 46 hearts performed worse on most short-axis test sets, consistent with having limited data from which to learn cine appearance. Third, using a CT library affected myocardial Dice more than cavity Dice. This suggests that the exemplars still need to show the contrast that defines the myocardial wall.

Our method adapts multi-atlas segmentation by using a pose estimate and the memory of a foundation model [36, 37]. Multi-atlas methods deform labelled volumes to match the target image and fuse the transferred labels. We align the library hearts rigidly using a small set of pose parameters and rely on the frozen model to adapt the segmentation to the target anatomy. Direction errors of 30° and centre errors of 20 mm each reduced Dice by less than one point. This tolerance allows us to estimate the pose from coarse masks.

Whole-heart segmentation improves delineation of the ventricles. The short-axis test sets label the ventricular structures. The atria and great vessels provide additional landmarks near and beyond the base. In particular, the presence of atria can indicate that a slice lies beyond the ventricles. Using all seven structures helps locate slices along the long axis more reliably than using ventricular extent alone. Target-labelled exemplars in these datasets provide only the ventricular masks, so the whole-heart library offers extra anatomical context.

The method complements supervised training. In our experiments, networks trained on labelled images from the target dataset achieved higher Dice on held-out cases from that dataset. The library is useful when local labels are unavailable. The method can also provide initial masks for experts annotating a new dataset. Reslicing the same volumes provides examples of the labelled structures in different views without retraining. Finally, the mask quality score helps prioritise cases for review.

At end-systole, propagation can retain ventricular masks on basal slices after the base has moved towards the apex. This reduces accuracy in long stacks. The method can also overestimate the level of the most basal slices and assign part of a ventricle to an atrium.

We developed the long-axis rules on CMR-Multi, the standard library views and part of M&Ms-2. The only independent long-axis test used four-chamber images from the M&Ms-2 test set. For single images, the method takes the view class as input. Voting correctly identified four of the five standard views but confused two-chamber with three-chamber images. We used cardiac motion to locate the heart in cine images.

The library can generate examples for any plane, but automatic pose estimation assumes a standard view. For random planes in CARE 2025, we therefore supplied the plane coordinates. Only this dataset had labels for all seven structures. CMR-Multi also included atrial labels in four-chamber views.

Labelled short-axis images were available in all five external datasets, four-chamber images in two and two-chamber images in one. None provided reference masks for three-chamber, LV outflow tract or arbitrary oblique views. These gaps limited multicentre validation of segmentation accuracy beyond the short axis.

The same approach could extend to other organs. Public datasets provide 3-D labels for many organs [40]. A similar library could support segmentation wherever a coarse mask reveals enough anatomy to locate and orient the imaging plane within the organ.

We presented a zero-shot method for whole-heart segmentation in cardiac MRI using a public library of labelled 3-D hearts. The method retrieves visually similar library planes and uses their images and labels as memory for frozen SAM 2. It then estimates the position and orientation of the target plane from the coarse masks and refines the segmentation using resliced exemplars. The method segments all seven cardiac structures together, which helps identify slices beyond the ventricles. It requires no additional training, target annotations or manual prompts. Across five public datasets, our short-axis Dice scores at end-diastole were close to those of frozen SAM 2 using target-labelled exemplars. Mean short-axis Dice exceeded that of the best training-free baseline by 23–31 points across the five datasets. On four of the five datasets, mean Dice was 6–17 points higher than that of nnU-Net trained on the same library. The same library supported long-axis segmentation and propagation through the cardiac cycle. On held-out hearts, it also supported segmentation of all seven structures across standard and randomly oriented planes of known pose. This approach can provide initial cardiac segmentations for scanners and protocols without local labels.

We plan to track the cardiac base during systole, test more views across centres and expand the library to cover more cardiac conditions and MR sequences. An optional interactive step would let users mark missed regions with positive points and regions to remove with negative points. We will test whether a policy trained with reinforcement learning can use these prompts to correct local errors while preserving accurate contours elsewhere.

# Methods

## The 3-D heart library and coordinate frames

The library contains $N$ public volumes with voxel-wise labels, $\{(V_i, \Lambda_i)\}_{i=1}^{N}$. We use the whole-heart segmentation data from the CARE 2025 challenge, which include the MM-WHS training volumes [38, 39, 43, 44]. Each label volume $\Lambda_i$ delineates the LV cavity, RV cavity, left atrium, right atrium, LV myocardium, ascending aorta and pulmonary artery. The main library contains the $N = 46$ magnetic resonance (MR) volumes (Fig. 2). We use the 40 computed tomography (CT) volumes from the same dataset in one experiment to examine the effect of library modality. We clip image intensities at the 1st and 99th percentiles and scale them to the range from 0 to 1.

We define a coordinate frame from each volume’s labels to identify corresponding planes across hearts. The mitral centre $\mathbf{m}$ is the centroid of the interface between the LV cavity and left atrium. The apex $\mathbf{a}$ is the point in the LV cavity farthest from $\mathbf{m}$. Using the cavity centroids $\mathbf{c}_{\mathrm{LV}}$ and $\mathbf{c}_{\mathrm{RV}}$, we define the frame as follows.

$$\mathbf{e}_3 = \frac{\mathbf{m}-\mathbf{a}}{L}, \quad L = \|\mathbf{m} - \mathbf{a}\|, \quad \mathbf{e}_1 = \frac{\mathbf{r}-(\mathbf{r}\cdot\mathbf{e}_3)\mathbf{e}_3}{\|\mathbf{r}-(\mathbf{r}\cdot\mathbf{e}_3)\mathbf{e}_3\|}, \quad \mathbf{e}_2 = \mathbf{e}_3 \times \mathbf{e}_1, \tag{1}$$

In Eq. (1), $\mathbf{r} = \mathbf{c}_{\mathrm{RV}} - \mathbf{c}_{\mathrm{LV}}$, and the origin lies halfway between $\mathbf{a}$ and $\mathbf{m}$. The long axis $\mathbf{e}_3$ points from the apex to the base, $\mathbf{e}_1$ points from the left to the right ventricle, and $L$ is the length of the long axis. The frames align the hearts by translation and rotation.

These coordinate frames allow us to reslice any heart and its label volume at any plane (Fig. 2a–e). We specify a plane $\pi = (\mathbf{n}, d)$ by its unit normal $\mathbf{n}$ in the heart frame and its signed distance $d$ from the origin. We define the reslicing operator as follows.

$$(x, y) = \mathcal{C}_i(\pi) \tag{2}$$

The operator returns the image $x$ and the label map $y$ of heart $i$ at the specified plane, pixel spacing, field of view and in-plane rotation. We simulate slice thickness by averaging thin parallel slices. Equation (2) therefore covers short-axis stacks, long-axis views and oblique planes.

## Indexing planes for retrieval

We build the plane index once to retrieve library images that are visually similar to a target image (Fig. 2f). For each volume, we distribute 200 normals over a hemisphere at intervals of about 10° and sample planes every 5 mm along each normal. We exclude planes with less than 2 $cm^2$ of labelled anatomy or with more than 20% of pixels outside the volume. This leaves 228,889 planes across the 46 MR volumes. We render each plane with a 160 mm × 160 mm field of view, a 224 × 224 pixel grid and an 8 mm slice thickness. We encode it with a frozen DINOv2 ViT-S/14 with registers [45, 46]. For each plane, the index stores its geometric parameters and the mean of its patch feature vectors, normalised to unit length. We regenerate the image from the original volume when needed.

## Segmentation with frozen SAM 2 and labelled exemplars

Frozen SAM 2 treats the labelled exemplars as earlier frames in a video [13]. We give the model $k$ exemplar images followed by the query image. The model handles each of the seven library structures as a separate object, even when the target dataset provides labels for fewer structures. For each exemplar, we use a structure’s label map as a mask prompt and supply an empty mask if the structure is absent. The query image receives no prompt. SAM 2 uses the exemplars in memory to predict one logit map per object. We assign each pixel to the object with the highest logit unless all logits are negative, in which case we assign it to the background. Thus, atria, great vessels and ventricular structures compete for the same pixels.

The two transposed convolutions in the SAM 2 mask decoder upsample the output and introduce ripples with periods of two and four pixels in the logit maps. Where two objects have similar logits, these ripples can cause the predicted label to alternate between them, producing a dotted pattern. Before comparing the logits across objects, we apply the separable kernel (1, 2, 2, 2, 1)/8 to each logit map to suppress ripples at both periods. Equation (3) summarises the operation.

$$\hat{y} = \mathcal{S}(x|E), \quad E = \{(x_j, y_j)\}_{j=1}^{k}, \tag{3}$$

In Eq. (3), $x$ is the query image, $E$ is the set of exemplars and $\hat{y}$ is the predicted label map for the seven structures. We retain the structures of interest from this map. For the short-axis datasets in this study, these are the three ventricular structures. The model also produces a logit for each mask. To score an image, we take the highest mask logit for each ventricular structure, clip it to the interval from −10 to +10 and average across the structures. We average the image scores for each case and use the resulting score to flag potentially unreliable segmentations. This requires no target labels.

## Segmentation of short-axis stacks

In step 1, we retrieve exemplars to obtain coarse masks before estimating the pose. We first locate the heart from its motion. For cine data, we compute the amplitude of the first temporal harmonic at each pixel, average it across slices and weight it with a broad Gaussian centred on the image. We then refine the location of the maximum using mean shift. For data without cine frames, we use the image centre. We use this location only to place a 192 mm crop for retrieval. On three slices, we compare each crop with the indexed planes at 12 in-plane rotations, with and without mirroring. We apply the combination with the highest mean similarity to the entire stack. We encode each slice and retrieve its 200 most similar planes. We then reslice the $k$ most similar planes, with at most two per heart, to match the query geometry. These exemplars yield the coarse seven-structure label map $\hat{y}^{(0)}$ in Eq. (3).

In step 2, we estimate the pose from the coarse masks. The pose includes the centre of each slice, the in-plane direction $\theta$, the base-to-apex direction $s$ and the level $t_z$ of each slice $z$. We classify a slice as ventricular if it contains the LV cavity or myocardium and if these two structures cover a larger area than the left atrium and aorta on that slice. We define the ventricular extent as the longest run of ventricular slices after bridging gaps of up to two slices. We fit a straight line to the LV centroids on these slices, rejecting outliers. The intersection of this line with each slice gives its centre. To estimate the in-plane direction, we sum the unit vectors from the LV to the RV, weighting each by the square root of the RV area on that slice.

$$\mathbf{v} = \sum_{z} \sqrt{A_z^{\mathrm{RV}}}\, \mathbf{u}_z, \quad \theta = \mathrm{atan2}(v_2, v_1), \tag{4}$$

In Eq. (4), $\mathbf{u}_z$ is the unit vector from the LV centroid to the RV centroid in slice $z$, and $A_z^{\mathrm{RV}}$ is the RV area in that slice. If the estimate $\theta$ is missing or differs from the circular mean of $\theta$ across stacks by more than 90°, we use that mean. The basal end of a stack is the end with the larger total area across the seven structures. This gives $s = \pm 1$. We assume that all stacks in a dataset follow the same slice storage convention. Under this assumption, the product of $s$ and the sign $d$ of the determinant of the voxel-to-world matrix is shared across its stacks. Each stack votes for a value of this product using the masks from step 1. We adopt the majority value across the dataset if it receives at least 75% of the votes. We then compute the level of slice $z$ as follows.

$$t_z = s\frac{(z-z_{\mathrm{mid}})\,\Delta z}{L_q}, \tag{5}$$

In Eq. (5), $\Delta z$ denotes slice spacing, $z_{\mathrm{mid}}$ is the ventricular midpoint and $L_q$ is the ventricular length. The level is −0.5 at the apex and +0.5 at the base. We retain the full range of slice levels, including values above +0.5 for slices beyond the base.

We estimate the ventricular midpoint and length by matching the predicted label maps to library label maps. For each library heart, we store short-axis label maps at levels −0.70, −0.65, …, +0.80 on a 64 × 64 pixel grid with a 160 mm field of view. The maps are centred on the LV and oriented by $\mathbf{e}_1$. We transform the predicted map of each slice to the same format using its estimated centre and direction. For each slice and candidate level, we compute the mean Dice across the seven structures and average the scores of the 12 best-matching library hearts. The parallel, equally spaced slices of a stack follow the linear relation in Eq. (5). We use a grid search to find the pair $(z_{\mathrm{mid}}, L_q)$ that gives the highest total agreement across slices, with $L_q$ restricted to 60–130 mm. The atria and great vessels help us locate slices beyond the base, even when the coarse segmentation incorrectly identifies a ventricle on an atrial slice.

In step 3, we reslice every library heart at the estimated pose to obtain exemplars on corresponding planes. For slice $z$, we reslice heart $i$ at the plane with normal $\mathbf{e}_3$ and position $t_z L_i$ along that heart’s long axis, as shown in Eq. (6).

$$E_z = \{\mathcal{C}_i(\mathbf{e}_3, t_z L_i; \theta, s\,h)\}_{i \in \mathcal{K}_z}, \quad \hat{y}_z^{(m)} = \mathcal{S}(x_z | E_z), \tag{6}$$

In Eq. (6), $L_i$ denotes the long-axis length of heart $i$, and $\mathcal{K}_z$ is the set of hearts with planes most similar to the query crop in feature space. Of the $k = 16$ exemplars, we reslice six at level $t_z$ and five each at levels one slice spacing below and above it, $t_z \pm \Delta z / L_q$. If the estimated level is off by one slice, the memory still includes exemplars at the correct level. Exemplars beyond the base show the atria and great vessels without ventricular masks. This allows SAM 2 to leave the ventricular masks empty on these slices. We centre each cut on the LV centroid of its heart, rotate it to $\theta$ and mirror it if $s\,h < 0$. The exemplars match the query pixel spacing and use a thickness equal to the query slice spacing, capped at 10 mm.

The handedness $h = c\,d$ combines the sign $d$ with a dataset-specific sign $c$ chosen without labels. We run a pose-matched pass for each sign with the three ventricular structures. Each stack votes for the sign giving the higher quality score, and we select the sign with the most votes. We run steps 2 and 3 in three rounds, starting from $\hat{y}^{(0)}$, $\hat{y}^{(1)}$ and $\hat{y}^{(2)}$, to produce the final label map $\hat{y}^{(3)}$.

## Temporal propagation through the cardiac cycle

We propagate the end-diastolic masks through the cine series because the library hearts are close to end-diastole. For each slice, we give SAM 2 a sequence of 16 exemplars, followed by the end-diastolic image with its final masks for all seven structures and then the subsequent cine frames in temporal order. The masks on the end-diastolic frame serve as prompts. Because the base moves towards the apex in systole, we reslice half of the exemplars at the target slice level and half one slice spacing towards the base. We process each slice independently. For each target frame, SAM 2 propagates the masks forwards or backwards from end-diastole, whichever requires fewer frames.

## Segmentation of single images, including long-axis views

To initialise segmentation of a single image, we reslice each library heart to obtain five standard views. The short-axis view passes through the ventricular midpoint. The four-chamber view passes through the apex and the centres of the mitral and tricuspid valves, and the two-chamber view is perpendicular to it. The three-chamber view passes through the long axis and the aortic valve, and the LV outflow-tract view is perpendicular to it. We render these views in the same way as the indexed planes. We average DINOv2 patch features in $8 \times 8$ cells to preserve spatial layout and distinguish in-plane orientations. We compare the query crop with these standard views at 36 in-plane angles, with and without mirroring. For each view class, we use the mean similarity of the eight best matches as its score.

We take the view class from the scan series and estimate a common orientation for all images of that class in a dataset. For that class, we select the in-plane angle and mirror state with the highest mean score across the dataset. Each image may deviate from the shared angle by up to 30°. We then reslice the 16 most similar standard views in the query orientation and use them as first-pass exemplars. We also tested whether the class could be inferred automatically. Each image votes for the class of its best match, and we take the class with the most votes. This comparison covers a 120 mm region around the heart and excludes cells that fall outside the library volume.

We use image motion and file metadata to position and orient long-axis images without labels. Because the heart can lie well away from the image centre, we centre the crop on cardiac motion. We weight the amplitude of the first temporal harmonic towards the image centre and smooth it over 8 mm. We then use the weighted centroid of the connected region above 15% of the maximum. Files from the same dataset can store a view in different array orientations. We therefore consider two coordinate frames. One uses the array axes. The other uses the mean slice normal and an in-plane patient axis derived from the file headers. When these frames give different orientations for an image, that image votes for the frame that gives the better match. We use the frame with the most votes.

For two-, three- and four-chamber views, we refine the pose by matching label maps. For each library heart, we store label maps for 36 planes containing the long axis, at 10° intervals in azimuth $\varphi$. The maps use a $64 \times 64$ pixel grid centred on the LV centroid. The field of view equals 3.5 times the square root of the LV area. We normalise the label map from the previous pass in the same way and rotate it through 36 in-plane angles $\psi$. For each pair $(\psi, \varphi)$, we calculate the mean Dice across structures and average it over the 12 best-matching library hearts. For each angle pair, we sum the agreement scores across the dataset and select the pair with the highest total as the shared pose. For each image, we search within ±30° in $\varphi$ and ±40° in $\psi$ of that pose. Images from the same patient share a pose.

To estimate the expected LV position, we take the median offset between the LV centroid and crop centre across the dataset. If there is no predicted LV, we use the pose of a neighbouring image or the dataset-level pose. If the predicted LV is more than 30 mm from the expected position, we apply the dataset-level pose at the expected position. We reslice the 16 library hearts with the highest agreement at plane $\varphi$, rotate by $\psi$ and scale each reslice to match the LV area of the query. We segment all seven structures and run three pose-matched passes. For single short-axis and outflow-tract images, we use the first-pass segmentation as the final result.

## Datasets and evaluation splits

We evaluated the method on five public datasets without using their labels as inputs to segmentation (Table 1). ACDC contains short-axis cine images from 150 patients at one centre, grouped into five diagnostic categories [4]. We used 80 patients from its training set for development and evaluated the official test set of 50 patients once. M&Ms includes short-axis cine images from four vendors [7]. The publicly released cases that we used come from five centres.

M&Ms-2 includes short-axis and four-chamber cine images of 360 subjects from three vendors [47]. Some M&Ms subjects also appear in M&Ms-2 with new annotations. We obtained M&Ms-2 after fixing the short-axis rules and segmented its short-axis stacks once. For the four-chamber images, we followed the challenge split. We developed the long-axis rules on the training and validation subsets and segmented the test subset once with the fixed rules.

CMR-Multi provides short-axis, four-chamber and two-chamber cine images with frame-by-frame labels [48, 49]. The MyoPS cases include two to six slices with a spacing of 12–23 mm. We used the balanced steady-state free precession images [50, 51, 52]. For cine datasets, we used the frames designated as end-diastole (ED) and end-systole (ES). For CMR-Multi, we used frame 0 for the ED evaluation. Each CMR-Multi long-axis view comprised three parallel slices, whereas M&Ms-2 provided one four-chamber slice per subject. From each dataset, we set aside a small bank of labelled cases for the reference configuration with target exemplars.

We prepared a second development set by reslicing one short-axis stack from each of the 46 library hearts. The slice spacing was 10 mm, and the slice normal was tilted by up to $10^\circ$ from the long axis. Each stack extended up to four slices beyond the base and up to two beyond the apex. We segmented each stack using the other 45 hearts. These stacks provide reference labels for all seven structures and the true level of each slice.

A third development set consisted of single images of the five standard views described above. We generated $256 \times 256$ images with a pixel spacing of 1.25 mm, centred on the labelled structures, and used one in-plane orientation per view. We randomly divided the 46 hearts into five folds. For each held-out heart, the library consisted of the 36 or 37 hearts in the other four folds. We treated each view as a separate dataset. One heart lacked the aortic valve landmark, so the three-chamber and outflow-tract views each contained 45 images. These images had neither cine frames nor file headers. We centred the crop on the image and used the array frame.

**Table 1.** Datasets and evaluation splits. The proposed method draws all exemplars from the whole-heart library. The labelled banks supply exemplars for the reference configuration with target labels.

| Dataset | Dataset characteristics | View | Labelled structures | Cases and volumes |
| --- | --- | --- | --- | --- |
| Whole-heart library | Public 3-D MRI volumes | 3-D | Seven | 46 MR volumes |
| Resliced library stacks | Leave one heart out | Short axis | Seven | 46 for development |
| Resliced library views | Five-fold split | Five views | Seven | 46 for development |
| ACDC | One centre, five diagnostic groups | Short axis | LV, RV, Myo | 80 development, 50 test, 20 bank |
| M&Ms | Five centres, four vendors | Short axis | LV, RV, Myo | 300 test, 20 bank |
| M&Ms-2 | Three vendors | Short axis | LV, RV, Myo | 345 test, 15 bank |
| M&Ms-2 | Three vendors | Four-chamber | LV, RV, Myo | 191 development, 154 test |
| CMR-Multi | Multiple centres | Short axis | LV, RV, Myo | 93 test, 20 bank |
| CMR-Multi | Multiple centres | Four-chamber | LV, RV, Myo, LA, RA | 99 development |
| CMR-Multi | Multiple centres | Two-chamber | LV, Myo | 100 development |
| MyoPS | Two to six slices per case | Short axis | LV, RV, Myo | 20 test, 5 bank |

## Ethics approval and informed consent

This study complies with all relevant ethical regulations. We conducted a secondary analysis of cardiac images and annotations from six publicly available datasets (CARE 2025, ACDC, M&Ms, M&Ms-2, CMR-Multi and MyoPS). All data had been de-identified before we obtained them. We used each dataset in accordance with the provider’s terms of use. The original data providers were responsible for obtaining ethics approval and informed consent where applicable [4, 7, 39, 47, 49, 50]. We recruited no participants and had no contact with them. We collected no new clinical data and had no access to patient identifiers. Under our institutional policy, no separate ethics approval was required for this secondary analysis. No additional informed consent was required.

## Methods used for comparison

We compared our method with three training-free baselines, a reference configuration of frozen SAM 2 and nnU-Net trained on either library stacks or labelled target images (Table 2). The three training-free baselines use frozen models to transfer labels from reference images. For each query patch, nearest-neighbour label transfer uses DINOv2 features to identify the most similar reference patches and transfer their labels [45]. PerSAM [32] and Matcher [33] derive point prompts for SAM [12] from a labelled reference image. For each slice, all baselines used the same query crop and drew their exemplars from the planes retrieved in step 1 of our method (described above). Label transfer used all 16 planes. PerSAM and Matcher used the single most similar plane among the 16. We ran the official code for each of these two methods once per ventricular structure. We selected the settings for the three baselines using ten ACDC development cases and kept them fixed across datasets (Supplementary Methods). All three baselines run without training or target labels.

The reference configuration measures the accuracy of frozen SAM 2 when target-labelled exemplars are available. It uses DINOv2 feature similarity to retrieve labelled images from the target dataset’s bank [17]. The exemplars contain labels for the three ventricular structures.

To compare methods with the same source of supervision, we trained nnU-Net on 368 short-axis stacks resliced from the 46 library hearts, eight per heart [5]. The stack axis was tilted by up to 15° from the long axis. We also used random in-plane rotation, mirroring with probability 0.5, a slice spacing of 8 or 10 mm and a random shift of the centre of up to 15 mm. We trained the two-dimensional nnU-Net v2 model for 250 epochs to segment the LV cavity, RV cavity and LV myocardium. We applied it to full short-axis images from all five datasets.

For the fully supervised comparison, we trained nnU-Net separately on M&Ms, M&Ms-2, CMR-Multi and MyoPS using the same configuration and training schedule. For short-axis stacks, we used five-fold cross-validation by subject, with 20–288 labelled subjects per training run. We used separate models for each long-axis view. On CMR-Multi, we used cross-validation to train a four-chamber model for five structures and a two-chamber model for the LV cavity and myocardium. For the M&Ms-2 four-chamber comparison, we trained a model on 200 development subjects and evaluated it on the test subset.

## Metrics and statistical analysis

We evaluated all masks with the same program. For short-axis stacks, we calculated the 3-D Dice coefficient for each case [53], averaged over the LV cavity, RV cavity and LV myocardium, and reported the 95th percentile of the Hausdorff distance [54]. We divided the slices with a reference LV label into thirds to define the slice levels. We multiplied voxel counts by voxel volume to compute volumes. To compute the ejection fraction, we subtracted the ES volume from the ED volume and divided the difference by the ED volume. We obtained LV mass by multiplying the ED myocardial volume by 1.05 g $mL^{-1}$. For each slice, we calculated the radii of two circles whose areas matched those enclosed by the epicardial and endocardial contours. We estimated wall thickness by subtracting the inner radius from the outer radius. We report means with 95% bootstrap confidence intervals across cases [55]. We compared methods on the same cases using the paired Wilcoxon signed-rank test [56] and assessed agreement for clinical indices using Bland–Altman analysis [57].

## Implementation and development sets

We used SAM 2.1 with the Hiera-large backbone and $k = 16$ exemplars. We resized images to 1,024 × 1,024 pixels. Each experiment ran on a single NVIDIA A40 GPU with 16-bit floating-point inference. A pose-matched pass for seven structures takes about 2.1 s per slice and uses 6 GB of memory. The full ED procedure takes about two minutes per stack. Propagation through a full cine series also takes about two minutes.

We developed the short-axis rules using the 80 ACDC development cases and the 46 library stacks. An earlier version segmented only the three ventricular structures and predicted ventricular masks on slices beyond the base. Such slices are common in M&Ms. We therefore extended the method to all seven structures. We fixed those rules on the two development sets and applied them to the ACDC test set, M&Ms, CMR-Multi and MyoPS.

We later added the logit filter to remove the dotted pattern (described above). We derived its kernel from the two ripple periods, checked it only on the development sets and then repeated all experiments with the filter. We obtained M&Ms-2 after this change and segmented its short-axis stacks once with the fixed rules. We had previously revised the rule for handedness after inspecting the M&Ms file headers.

We developed the long-axis rules using the CMR-Multi long-axis images, the standard views resliced from the library and the four-chamber images of the 191 M&Ms-2 development subjects. We report results on these images as development results. We then fixed the rules and segmented the four-chamber images of the 154 M&Ms-2 test subjects once. The ablation experiments used the 80 ACDC development cases, the library stacks and a fixed random subset of 80 M&Ms cases, with 20 cases per vendor.

### Use of AI-assisted tools

We used GPT (OpenAI) to assist with writing the code for this study.

## Data availability

The public datasets are available under their providers’ terms. They include the CARE 2025 whole-heart segmentation data, ACDC, M&Ms, M&Ms-2, MyoPS and CMR-Multi. They can be requested at https://zmic.org.cn/care_2025/track1/ (CARE 2025), https://www.creatis.insa-lyon.fr/Challenge/acdc/ (ACDC), https://www.ub.edu/mnms/ (M&Ms), https://www.ub.edu/mnms-2/ (M&Ms-2), https://zmiclab.github.io/zxh/0/myops20/ (MyoPS) and https://huggingface.co/datasets/TaipingQu/CMR-MULTI (CMR-Multi). We do not redistribute the datasets. Supplementary Tables 1 and 4 give the results and the clinical indices by method and test set.

## Code availability

The full source code will be publicly available at https://github.com/hamdoggy/all_heart_structure_seg. The code is available to the editors and reviewers as Supplementary Software 1.

## Acknowledgements

This work was supported in part by the National Science Foundation of China (NSFC) under Grants 62472142, in part by the Jing-Jin-Ji Incorporation Project of the Natural Science Foundation of Hebei Province under Grant H2024202009, in part by the Natural Science Foundation of Tianjin under Grants 24JCZXJC00080, and in part by the Key Research and Development Program of Guangdong Province (No. 2025B1111020001), the Shenzhen STIB programs (No. CJGJZD20230724093303007, and KJZD20240903101259001), the Xisike Clinical Oncology Research Foundation（Y-2024AZ(NSCLC)MS-0156).

## Author contributions

J.C. and X.H. contributed equally to this work. J.C. wrote most of the code and drafted the manuscript. X.H. co-designed the method and analysed the results. K.L. curated the datasets. W.L. verified the results. W.Z. helped interpret the clinical findings. Y.W. and S.Z. supervised the research and secured funding.

## Competing interests

The authors declare no competing interests.

# Supplementary Information

# Training-free, target-annotation-free, zero-shot whole-heart segmentation across MRI views, datasets and centres using one anatomical library

Jie Cao[1,5], Xiaoke Hao[1,5], Ke Lv[2], Weipeng Liu[1],
Wenxue Zhang[3*], Yuanquan Wang[1*] and Shoujun Zhou[4*]

[1] School of Artificial Intelligence, Hebei University of Technology, Tianjin 300401, China.
[2] School of Engineering Science, University of Chinese Academy of Sciences, Beijing 101408, China.
[3] Tianjin Medical University General Hospital, Tianjin 300052, China.
[4] Shenzhen Institutes of Advanced Technology, Chinese Academy of Sciences, Shenzhen 518055, China.
[5] Jie Cao and Xiaoke Hao contributed equally to this work.

[*] **Corresponding authors**
Wenxue Zhang wenxuezhang@tmu.edu.cn
Yuanquan Wang 2015014@hebut.edu.cn
Shoujun Zhou sj.zhou@siat.ac.cn

This file contains Supplementary Methods, Supplementary Figs. 1–4 and Supplementary Tables 1–4.

## Supplementary Methods

We configured the three training-free baselines as follows. For nearest-neighbour label transfer, we used patch features from DINOv2 ViT-L/14 at $896 \times 896$ pixels. For each query patch, we found the 400 most similar patches across the 16 retrieved planes. We weighted their labels by applying a softmax with a temperature of 0.1 to the cosine similarities. The seven library structures and the background competed for each patch. We ran PerSAM in its training-free form and Matcher in its one-shot form with the official COCO-$20^i$ settings. Both used SAM ViT-H. These two methods segment one object at a time and assume that the object is present in the image. We therefore segmented a structure on a slice only if the most similar retrieved plane contained it, and we used that plane as the reference image. Where two masks overlapped, we assigned the pixel to the smaller mask. Among the settings we tested, including the official Matcher settings for three benchmarks, these gave the highest mean Dice on the ten ACDC development cases.

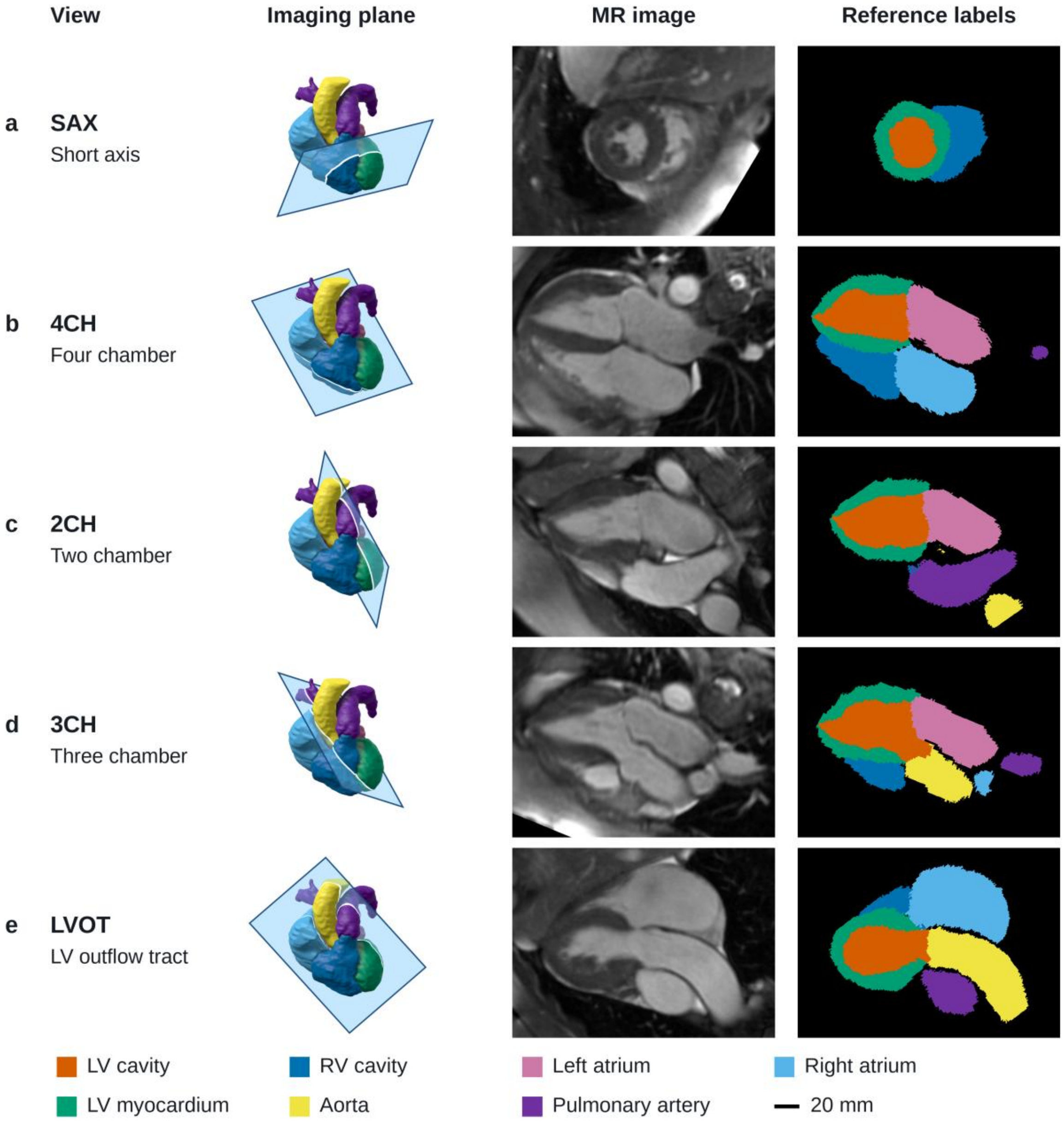

**Supplementary Fig. 1.** Five standard views of one CARE 2025 heart. Each row shows the imaging plane (blue rectangle), the corresponding MR image and the reference labels. The LV cavity (orange) appears nearly circular in the short-axis view (a) and elongated in the four-chamber view (b).

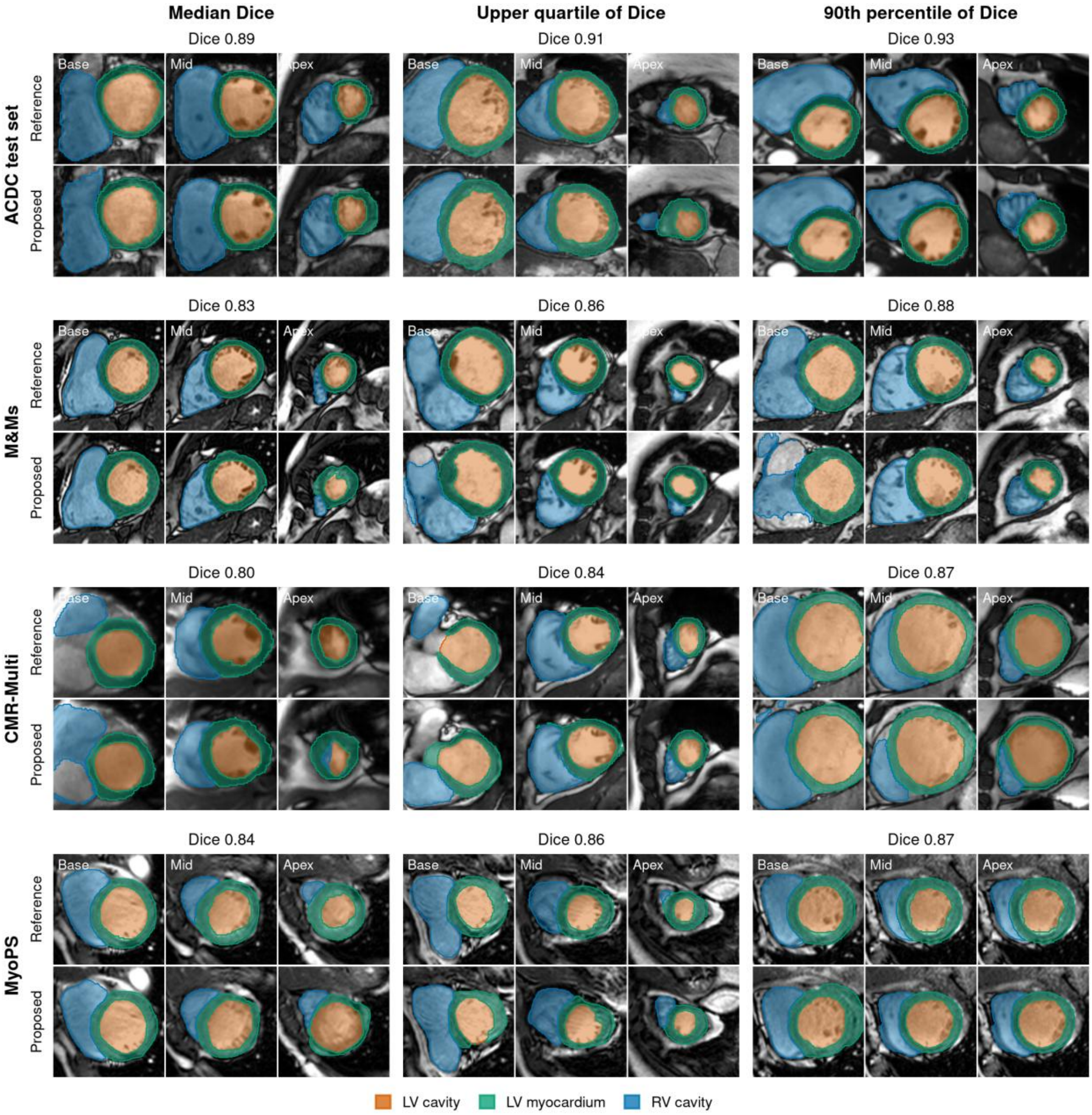

**Supplementary Fig. 2.** Representative end-diastolic segmentations. For the ACDC test set, M&Ms, CMR-Multi and MyoPS, we show the cases closest to the median, upper quartile and 90th percentile of Dice. Each case includes basal, mid-ventricular and apical slices. The top row of each block shows the reference masks, and the bottom row shows our predictions for the same three labelled structures.

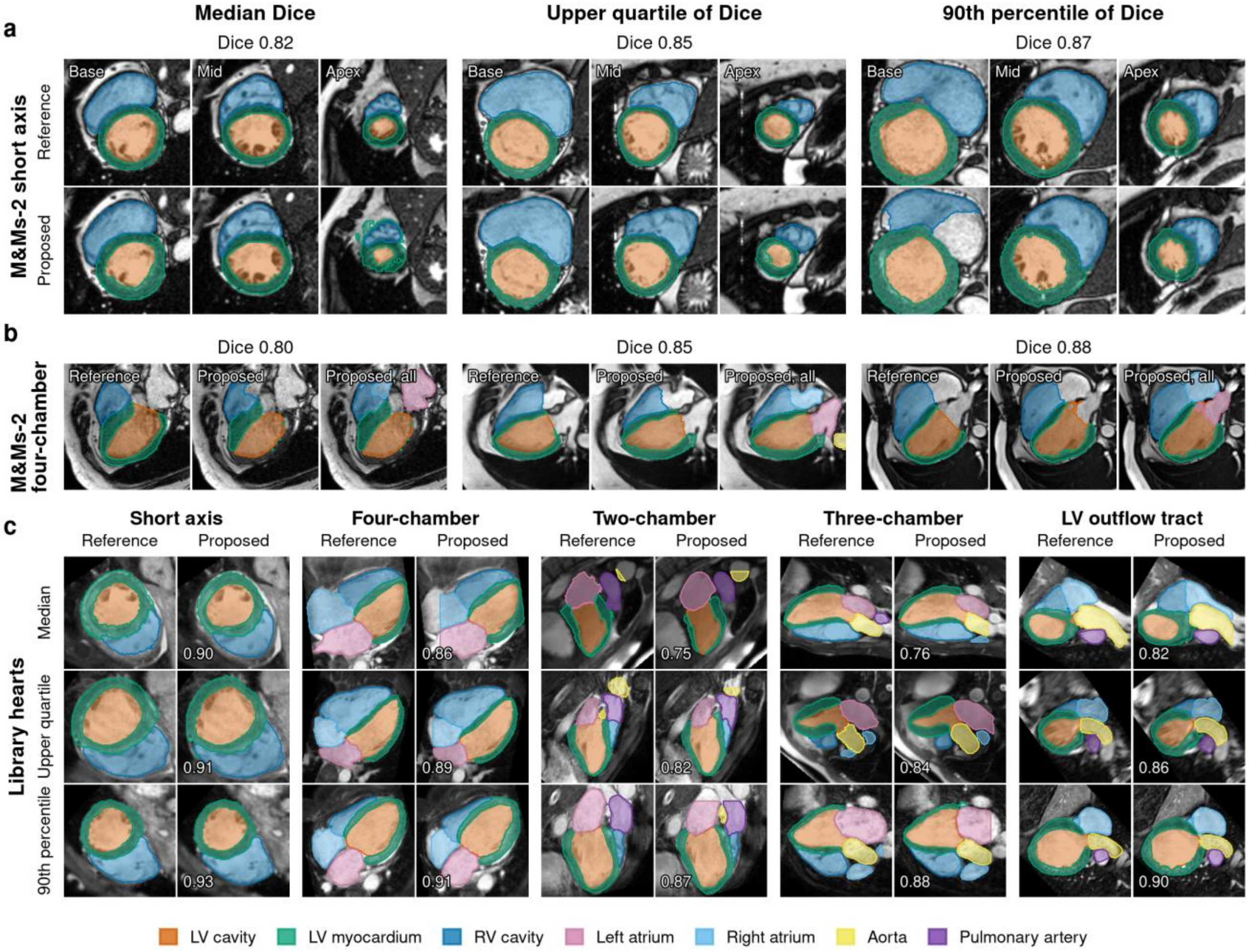

**Supplementary Fig. 3.** Representative results on M&Ms-2 and the five standard library views. As in Supplementary Fig. 2, the cases are closest to the median, upper quartile and 90th percentile of Dice. (a) Basal, mid-ventricular and apical slices of M&Ms-2 short-axis stacks, showing the three labelled structures. (b) Four-chamber images from the M&Ms-2 test set. For each case, we show the reference, the corresponding three predicted structures, and the full seven-structure prediction. (c) Individual images of the five standard views resliced from library hearts. Each heart was segmented using the other four folds. The reference labels cover all seven structures. The numbers indicate mean Dice across the structures in each image. Straight mask borders mark the edge of the 192 mm crop used in the pose-matched passes.

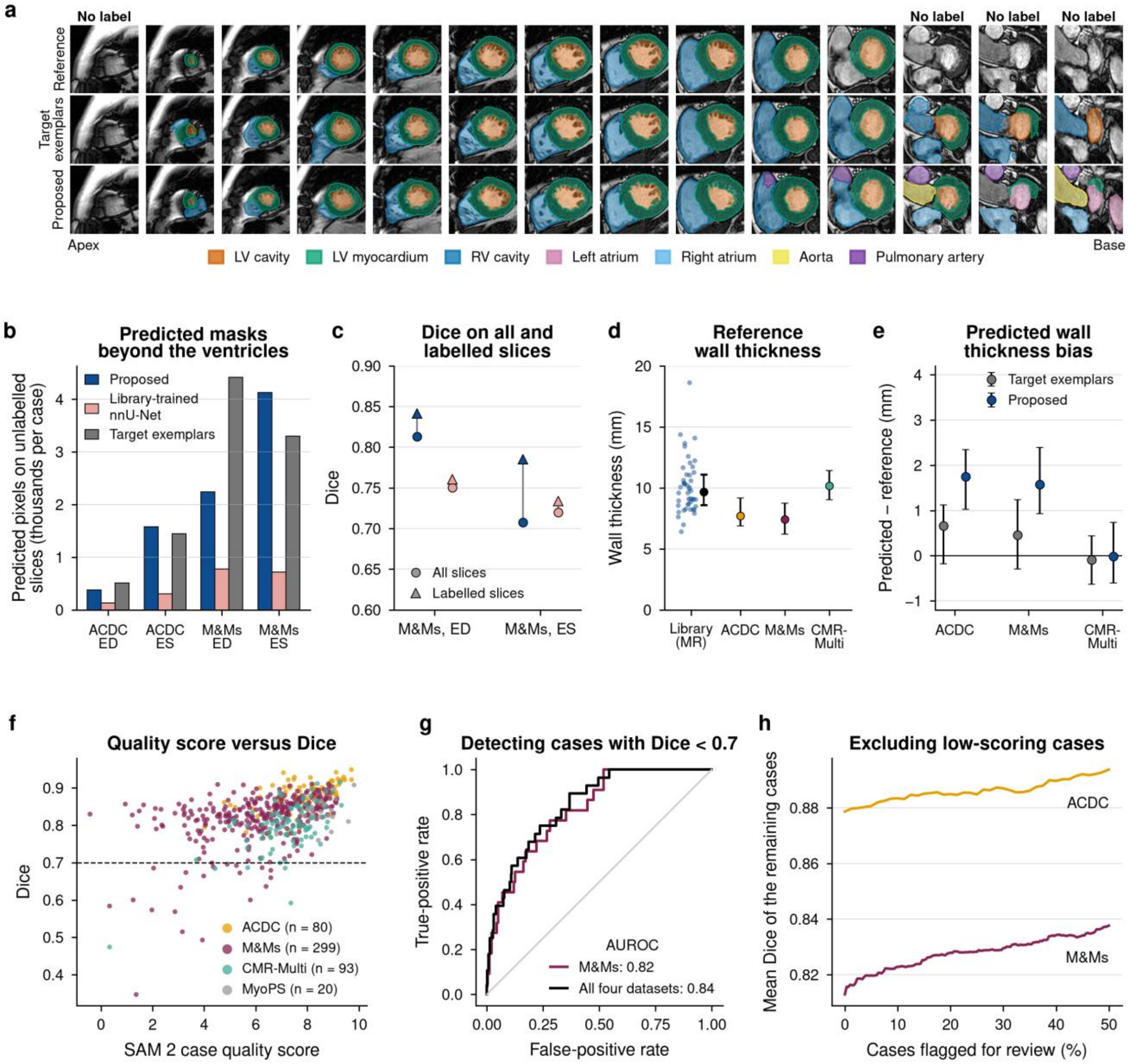

**Supplementary Fig. 4.** Segmentation beyond the ventricles, annotation conventions and quality control without target labels. (a) All slices of an end-diastolic M&Ms stack from apex to base. The rows show the reference, SAM 2 with target-labelled exemplars, and our masks for all seven structures. The case is the median by Dice for our method among the 64 cases with at least four slices without reference labels. (b) Number of predicted pixels per case on slices without reference labels. (c) Dice across all slices and across labelled slices only, using the same colours as in (b). (d) Median and quartiles of wall thickness in the library and reference masks. (e) Predicted wall thickness minus reference wall thickness. (f) Quality score versus Dice for each case. (g) Detection of cases with a Dice below 0.7 using the quality score. (h) Mean Dice after excluding the lowest-scoring cases. One M&Ms case had no quality score and was assigned the lowest score for (g) and (h).

Supplementary Table 1 reports the results by method and test set at end-diastole and end-systole. Supplementary Table 4 reports clinical indices for ACDC and M&Ms.

**Supplementary Table 1.** Results by method and test set, including Dice by structure, mean Dice with a 95% bootstrap confidence interval, mean Dice on labelled slices, the 95th percentile of the Hausdorff distance (HD95), and the number of cases with mean Dice below 0.7. The last column gives the paired difference from our method and the Wilcoxon signed-rank test result. All methods within a block use the same cases. HD95 is undefined for an empty mask, so we report it over 299 cases for our method on M&Ms.

| Method | *Cases* | LV | RV | Myo | Mean Dice (95% CI) | Dice on labelled slices | HD95 (mm) LV / RV / Myo | Dice < 0.7 (n) | Difference from proposed method |
|---|---|---|---|---|---|---|---|---|---|
| **ACDC development (80), ED** | | | | | | | | | |
| DINOv2 label transfer | 80 | 0.709 | 0.389 | 0.628 | 0.576 (0.549–0.602) | 0.577 | 45.2 / 50.8 / 23.9 | 68 | −30.3 ($p < 0.001$) |
| PerSAM | 80 | 0.258 | 0.154 | 0.104 | 0.172 (0.158–0.187) | 0.172 | 68.5 / 94.9 / 73.2 | 80 | −70.7 ($p < 0.001$) |
| Matcher | 80 | 0.369 | 0.200 | 0.147 | 0.238 (0.220–0.257) | 0.239 | 67.6 / 94.6 / 69.9 | 80 | −64.0 ($p < 0.001$) |
| Initial retrieval (pass 0) | 80 | 0.793 | 0.508 | 0.681 | 0.661 (0.628–0.691) | 0.662 | 21.3 / 46.0 / 17.3 | 46 | −21.8 ($p < 0.001$) |
| Proposed method | 80 | 0.933 | 0.886 | 0.817 | 0.879 (0.870–0.887) | 0.882 | 5.6 / 10.7 / 6.0 | 0 | |
| SAM 2 with target exemplars | 80 | 0.941 | 0.888 | 0.841 | 0.890 (0.882–0.899) | 0.894 | 6.6 / 14.5 / 4.2 | 0 | +1.2 ($p = 0.002$) |
| Library-trained nnU-Net | 80 | 0.892 | 0.751 | 0.773 | 0.805 (0.783–0.824) | 0.806 | 8.6 / 13.8 / 8.9 | 8 | −7.3 ($p < 0.001$) |
| **ACDC development (80), ES** | | | | | | | | | |
| Proposed method (propagation) | 80 | 0.868 | 0.715 | 0.828 | 0.803 (0.788–0.818) | 0.823 | 8.6 / 19.0 / 8.2 | 7 | |
| SAM 2 with target exemplars | 80 | 0.860 | 0.727 | 0.844 | 0.811 (0.792–0.828) | 0.830 | 13.3 / 19.8 / 10.5 | 8 | +0.7 ($p = 0.1$) |
| Library-trained nnU-Net | 80 | 0.827 | 0.643 | 0.787 | 0.752 (0.723–0.779) | 0.757 | 10.3 / 16.8 / 11.5 | 17 | −5.1 ($p < 0.001$) |
| **ACDC test (50), ED** | | | | | | | | | |
| DINOv2 label transfer | 50 | 0.725 | 0.408 | 0.638 | 0.590 (0.564–0.617) | 0.594 | 43.8 / 51.0 / 21.0 | 41 | −29.1 ($p < 0.001$) |
| PerSAM | 50 | 0.305 | 0.171 | 0.091 | 0.189 (0.165–0.215) | 0.193 | 68.9 / 95.2 / 75.7 | 50 | −69.3 ($p < 0.001$) |
| Matcher | 50 | 0.361 | 0.203 | 0.150 | 0.238 (0.215–0.261) | 0.241 | 72.6 / 98.3 / 70.4 | 50 | −64.4 ($p < 0.001$) |
| Initial retrieval (pass 0) | 50 | 0.813 | 0.568 | 0.670 | 0.684 (0.642–0.723) | 0.690 | 15.2 / 40.3 / 20.8 | 23 | −19.8 ($p < 0.001$) |
| Proposed method | 50 | 0.931 | 0.894 | 0.821 | 0.882 (0.868–0.893) | 0.889 | 4.9 / 8.3 / 7.8 | 1 | |
| SAM 2 with target exemplars | 50 | 0.941 | 0.888 | 0.840 | 0.890 (0.880–0.899) | 0.900 | 5.6 / 13.6 / 4.6 | 0 | +0.8 ($p = 0.074$) |
| Library-trained nnU-Net | 50 | 0.904 | 0.762 | 0.768 | 0.811 (0.793–0.828) | 0.814 | 7.8 / 13.4 / 6.5 | 3 | −7.0 ($p < 0.001$) |
| **ACDC test (50), ES** | | | | | | | | | |
| Proposed method (propagation) | 50 | 0.813 | 0.750 | 0.815 | 0.793 (0.777–0.809) | 0.845 | 11.5 / 15.5 / 11.7 | 5 | |
| SAM 2 with target exemplars | 50 | 0.814 | 0.730 | 0.822 | 0.789 (0.769–0.808) | 0.837 | 16.5 / 23.4 / 17.6 | 7 | −0.4 ($p = 0.81$) |
| Library-trained nnU-Net | 50 | 0.833 | 0.663 | 0.797 | 0.764 (0.738–0.789) | 0.776 | 9.0 / 15.9 / 7.8 | 11 | −2.8 ($p = 0.003$) |
| **M&Ms (300), ED** | | | | | | | | | |
| DINOv2 label transfer | 300 | 0.660 | 0.327 | 0.569 | 0.518 (0.506–0.531) | 0.535 | 44.8 / 40.5 / 27.3 | 286 | −29.5 ($p < 0.001$) |
| PerSAM | 300 | 0.213 | 0.119 | 0.067 | 0.133 (0.126–0.140) | 0.155 | 78.1 / 93.5 / 79.8 | 300 | −68.0 ($p < 0.001$) |
| Matcher | 300 | 0.299 | 0.139 | 0.096 | 0.178 (0.169–0.186) | 0.204 | 74.4 / 94.7 / 76.1 | 300 | −63.5 ($p < 0.001$) |
| Initial retrieval (pass 0) | 300 | 0.735 | 0.454 | 0.623 | 0.604 (0.587–0.620) | 0.632 | 25.1 / 50.0 / 24.9 | 215 | −20.9 ($p < 0.001$) |
| Proposed method | 300 | 0.889 | 0.816 | 0.734 | 0.813 (0.803–0.822) | 0.842 | 10.2 / 15.0 / 12.3 | 22 | |
| SAM 2 with target exemplars | 300 | 0.881 | 0.779 | 0.764 | 0.808 (0.801–0.816) | 0.857 | 16.1 / 23.5 / 11.0 | 22 | −0.5 ($p = 0.003$) |
| Library-trained nnU-Net | 300 | 0.833 | 0.712 | 0.707 | 0.751 (0.735–0.765) | 0.760 | 12.0 / 16.0 / 10.3 | 67 | −6.2 ($p < 0.001$) |
| Target-trained nnU-Net | 300 | 0.951 | 0.919 | 0.863 | 0.911 (0.907–0.915) | 0.916 | 3.9 / 4.2 / 3.5 | 0 | +9.8 ($p < 0.001$) |

| Method | *Cases* | LV | RV | Myo | Mean Dice (95% CI) | Dice on labelled slices | HD95 (mm) LV / RV / Myo | Dice < 0.7 (n) | Difference from proposed method |
| --- | --- | --- | --- | --- | --- | --- | --- | --- | --- |
| **M&Ms (300), ES** | | | | | | | | | |
| Proposed method (propagation) | 300 | 0.733 | 0.646 | 0.744 | 0.708 (0.695–0.718) | 0.785 | 18.1 / 25.3 / 15.6 | 111 | |
| SAM 2 with target exemplars | 300 | 0.766 | 0.647 | 0.786 | 0.733 (0.723–0.743) | 0.801 | 21.0 / 28.6 / 16.3 | 90 | +2.5 ($p < 0.001$) |
| Library-trained nnU-Net | 300 | 0.771 | 0.638 | 0.750 | 0.720 (0.702–0.736) | 0.734 | 12.3 / 16.5 / 11.2 | 93 | +1.2 ($p < 0.001$) |
| Target-trained nnU-Net | 300 | 0.901 | 0.863 | 0.877 | 0.880 (0.874–0.886) | 0.889 | 4.5 / 5.5 / 4.1 | 6 | +17.3 ($p < 0.001$) |
| **CMR-Multi short axis (93), frame 0** | | | | | | | | | |
| DINOv2 label transfer | 93 | 0.718 | 0.391 | 0.583 | 0.564 (0.545–0.583) | 0.566 | 36.5 / 34.4 / 18.6 | 86 | −23.4 ($p < 0.001$) |
| PerSAM | 93 | 0.138 | 0.088 | 0.100 | 0.109 (0.100–0.118) | 0.110 | 76.4 / 88.5 / 68.0 | 93 | −69.0 ($p < 0.001$) |
| Matcher | 93 | 0.315 | 0.148 | 0.143 | 0.202 (0.187–0.218) | 0.207 | 67.3 / 85.2 / 63.8 | 93 | −59.6 ($p < 0.001$) |
| Initial retrieval (pass 0) | 93 | 0.783 | 0.499 | 0.666 | 0.649 (0.623–0.674) | 0.652 | 21.8 / 43.6 / 20.8 | 57 | −14.9 ($p < 0.001$) |
| Proposed method | 93 | 0.898 | 0.704 | 0.793 | 0.798 (0.784–0.811) | 0.802 | 10.9 / 17.5 / 8.6 | 6 | |
| SAM 2 with target exemplars | 93 | 0.926 | 0.760 | 0.835 | 0.840 (0.831–0.849) | 0.847 | 5.5 / 16.4 / 6.0 | 0 | +4.2 ($p < 0.001$) |
| Library-trained nnU-Net | 93 | 0.808 | 0.497 | 0.573 | 0.626 (0.589–0.663) | 0.627 | 10.5 / 21.8 / 10.8 | 53 | −17.2 ($p < 0.001$) |
| Target-trained nnU-Net | 93 | 0.945 | 0.880 | 0.884 | 0.903 (0.897–0.909) | 0.906 | 2.9 / 6.0 / 2.5 | 0 | +10.5 ($p < 0.001$) |
| **MyoPS (20)** | | | | | | | | | |
| DINOv2 label transfer | 20 | 0.638 | 0.406 | 0.545 | 0.530 (0.474–0.587) | 0.530 | 35.0 / 26.4 / 17.6 | 17 | −30.7 ($p < 0.001$) |
| PerSAM | 20 | 0.219 | 0.219 | 0.095 | 0.178 (0.152–0.205) | 0.178 | 63.1 / 78.7 / 72.7 | 20 | −65.9 ($p < 0.001$) |
| Matcher | 20 | 0.337 | 0.195 | 0.141 | 0.224 (0.184–0.267) | 0.224 | 58.6 / 80.0 / 65.1 | 20 | −61.3 ($p < 0.001$) |
| Initial retrieval (pass 0) | 20 | 0.774 | 0.598 | 0.670 | 0.680 (0.608–0.744) | 0.680 | 14.8 / 25.8 / 14.5 | 7 | −15.7 ($p < 0.001$) |
| Proposed method | 20 | 0.862 | 0.880 | 0.769 | 0.837 (0.821–0.853) | 0.837 | 5.2 / 6.7 / 5.0 | 0 | |
| SAM 2 with target exemplars | 20 | 0.881 | 0.884 | 0.820 | 0.862 (0.853–0.871) | 0.862 | 4.1 / 8.5 / 3.8 | 0 | +2.5 ($p = 0.004$) |
| Library-trained nnU-Net | 20 | 0.857 | 0.876 | 0.792 | 0.842 (0.824–0.858) | 0.842 | 4.9 / 5.7 / 4.2 | 0 | +0.5 ($p = 0.65$) |
| Target-trained nnU-Net | 20 | 0.898 | 0.906 | 0.868 | 0.891 (0.880–0.900) | 0.891 | 4.7 / 3.4 / 2.5 | 0 | +5.3 ($p < 0.001$) |
| **M&Ms-2 (345), ED** | | | | | | | | | |
| DINOv2 label transfer | 345 | 0.665 | 0.309 | 0.534 | 0.502 (0.492–0.512) | 0.515 | 40.8 / 37.9 / 25.1 | 338 | −31.1 ($p < 0.001$) |
| PerSAM | 345 | 0.211 | 0.125 | 0.066 | 0.134 (0.127–0.140) | 0.153 | 75.9 / 94.1 / 79.0 | 345 | −68.0 ($p < 0.001$) |
| Matcher | 345 | 0.333 | 0.159 | 0.097 | 0.196 (0.188–0.205) | 0.219 | 68.8 / 91.9 / 73.8 | 345 | −61.7 ($p < 0.001$) |
| Initial retrieval (pass 0) | 345 | 0.712 | 0.435 | 0.561 | 0.569 (0.555–0.584) | 0.591 | 26.7 / 47.0 / 30.0 | 284 | −24.4 ($p < 0.001$) |
| Proposed method | 345 | 0.889 | 0.837 | 0.714 | 0.813 (0.807–0.819) | 0.836 | 10.4 / 15.0 / 11.8 | 17 | |
| Proposed method with reference pose | 345 | 0.903 | 0.854 | 0.722 | 0.827 (0.822–0.831) | 0.840 | 7.4 / 12.1 / 10.1 | 3 | +1.3 ($p < 0.001$) |
| SAM 2 with target exemplars | 345 | 0.886 | 0.800 | 0.742 | 0.809 (0.803–0.815) | 0.860 | 18.7 / 25.2 / 12.2 | 21 | −0.4 ($p = 0.2$) |
| Library-trained nnU-Net | 345 | 0.771 | 0.631 | 0.663 | 0.688 (0.671–0.705) | 0.694 | 13.8 / 18.6 / 11.4 | 138 | −12.5 ($p < 0.001$) |
| Target-trained nnU-Net | 345 | 0.961 | 0.940 | 0.874 | 0.925 (0.922–0.928) | 0.929 | 3.6 / 4.3 / 3.0 | 0 | +11.2 ($p < 0.001$) |

**Supplementary Table 2.** Ablation and sensitivity analyses at end-diastole, reported as mean Dice. The analysis used 80 ACDC development cases and a fixed subset of 80 M&Ms cases. We varied the number of exemplars, library size and model size in one pose-matched pass from the final masks. The default used $k = 16$ exemplars, 46 hearts and the large model. Of $k$ exemplars, we resliced $\lfloor k/3 \rfloor$ at each adjacent level. Each component change is reported as a paired difference in Dice points relative to the full method or the default single pass. The earlier version used three ventricular structures, estimated the slice level from their extent and ran two pose-matched passes. An asterisk ($^*$) indicates a 95% bootstrap confidence interval that excludes zero.

| Design factor | Setting | ACDC | M&Ms |
| --- | --- | --- | --- |
| Exemplars per slice $k$ | 3 / 4 / 6 | 0.860 / 0.868 / 0.872 | 0.800 / 0.807 / 0.814 |
| | 8 / 16 / 32 | 0.877 / 0.879 / 0.879 | 0.818 / 0.820 / 0.820 |
| Hearts in the library | 5 / 10 / 20 / 46 | 0.858 / 0.869 / 0.877 / 0.879 | 0.805 / 0.814 / 0.819 / 0.820 |
| SAM 2 model size | Tiny / small / base+ / large | 0.864 / 0.874 / 0.871 / 0.879 | 0.799 / 0.817 / 0.816 / 0.820 |
| Pose-matched passes | 0 / 1 / 2 / 3 | 0.661 / 0.860 / 0.876 / 0.879 | 0.592 / 0.794 / 0.817 / 0.817 |
| Component change | | Dice points | Dice points |
| Three ventricular structures (earlier version) | Full method | $-0.9^*$ | $-4.1^*$ |
| Level estimated from ventricular extent | Full method | $-2.6^*$ | −0.6 |
| Stack-specific slice order | Full method | −0.7 | 0.0 |
| Stack-specific in-plane direction | Full method | $-1.9^*$ | $-2.8^*$ |
| Exemplars at a single level | Full method | + 0.2 | −0.1 |
| Two pose-matched passes | Full method | −0.3 | 0.0 |
| Randomly selected hearts | Single pass | −0.1 | + 0.1 |
| CT-only library | Single pass | $-4.2^*$ | $-4.1^*$ |
| Combined MR and CT library | Single pass | + 0.2 | −0.2 |

**Supplementary Table 3.** Clinical indices estimated from our predicted masks. Bias is the predicted value minus the reference value, and $r$ denotes Pearson’s correlation coefficient. Supplementary Table 4 compares the three methods on ACDC and M&Ms.

| Dataset | Clinical index | Bias | $r$ |
| --- | --- | --- | --- |
| ACDC, 130 cases | LV end-diastolic volume | −12.0 mL | 0.98 |
| | LV ejection fraction | −4.2 points | 0.95 |
| | LV mass | + 30.3 g | 0.96 |
| M&Ms, 300 cases | LV end-diastolic volume | −6.6 mL | 0.96 |
| CMR-Multi, 30 cine cases | LV ejection fraction | + 1.8 points | 0.95 |

**Supplementary Table 4.** Clinical indices derived from the predicted masks. Bias is the predicted value minus the reference value. MAE is the mean absolute error, and $r$ denotes Pearson’s correlation coefficient. The limits of agreement are the bias plus or minus 1.96 standard deviations. EDV denotes end-diastolic volume, ESV denotes end-systolic volume, EF denotes ejection fraction, and LVM denotes left ventricular mass. We report ejection fractions for 299 M&Ms cases with our method. In one case, the predicted end-diastolic volume was zero, so the ejection fraction was undefined.

| Dataset and method | Clinical index | Mean reference value | Bias | Limits of agreement | MAE | $r$ |
| --- | --- | --- | --- | --- | --- | --- |
| ACDC development (80), Proposed method | LVEDV (mL) | 165.4 | −12.1 | −40.9 to +16.8 | 13.4 | 0.986 |
| | LVESV (mL) | 99.7 | −4.5 | −34.5 to +25.5 | 11.6 | 0.987 |
| | LVEF (%) | 46.4 | −2.6 | −13.3 to +8.2 | 4.4 | 0.962 |
| | LVM (g) | 131.1 | +28.5 | −10.3 to +67.3 | 29.3 | 0.954 |
| | RVEDV (mL) | 154.7 | +0.2 | −34.7 to +35.1 | 12.7 | 0.950 |
| | RVESV (mL) | 87.6 | +32.0 | −14.1 to +78.1 | 33.9 | 0.901 |
| | RVEF (%) | 46.5 | −22.3 | −46.0 to +1.4 | 22.3 | 0.762 |
| ACDC development (80), SAM 2 with target exemplars | LVEDV (mL) | 165.4 | −4.5 | −31.3 to +22.2 | 9.7 | 0.986 |
| | LVESV (mL) | 99.7 | −4.2 | −38.9 to +30.5 | 11.4 | 0.980 |
| | LVEF (%) | 46.4 | −0.4 | −16.8 to +16.1 | 5.5 | 0.907 |
| | LVM (g) | 131.1 | +6.2 | −20.7 to +33.1 | 11.5 | 0.976 |
| | RVEDV (mL) | 154.7 | +14.9 | −17.9 to +47.8 | 17.2 | 0.955 |
| | RVESV (mL) | 87.6 | +26.9 | −23.1 to +76.9 | 30.1 | 0.883 |
| | RVEF (%) | 46.5 | −12.3 | −41.0 to +16.5 | 15.6 | 0.619 |
| ACDC development (80), Library-trained nnU-Net | LVEDV (mL) | 165.4 | −20.8 | −58.2 to +16.5 | 21.6 | 0.966 |
| | LVESV (mL) | 99.7 | −9.7 | −48.4 to +28.9 | 15.2 | 0.971 |
| | LVEF (%) | 46.4 | −3.3 | −35.3 to +28.7 | 8.4 | 0.726 |
| | LVM (g) | 131.1 | +35.4 | −11.1 to +81.9 | 35.9 | 0.937 |
| | RVEDV (mL) | 154.7 | −53.1 | −133.2 to +26.9 | 53.7 | 0.696 |
| | RVESV (mL) | 87.6 | −28.5 | −99.8 to +42.8 | 32.0 | 0.743 |
| | RVEF (%) | 46.5 | −1.6 | −34.0 to +30.8 | 11.9 | 0.725 |
| ACDC test (50), Proposed method | LVEDV (mL) | 176.6 | −12.0 | −51.1 to +27.2 | 14.2 | 0.963 |
| | LVESV (mL) | 98.6 | +1.7 | −41.6 to +45.0 | 15.3 | 0.970 |
| | LVEF (%) | 50.7 | −6.8 | −20.4 to +6.9 | 7.6 | 0.956 |
| | LVM (g) | 133.7 | +33.0 | −6.6 to +72.7 | 33.9 | 0.964 |
| | RVEDV (mL) | 171.5 | +0.5 | −47.9 to +48.9 | 13.5 | 0.933 |
| | RVESV (mL) | 94.2 | +30.8 | −21.7 to +83.3 | 34.8 | 0.854 |
| | RVEF (%) | 46.6 | −18.8 | −37.1 to −0.4 | 18.8 | 0.719 |

| Dataset and method | Clinical index | Mean reference value | Bias | Limits of agreement | MAE | $r$ |
|---|---|---|---|---|---|---|
| ACDC test (50), SAM 2 with target exemplars | LVEDV (mL) | 176.6 | −4.1 | −25.9 to +17.8 | 9.5 | 0.988 |
| | LVESV (mL) | 98.6 | −2.1 | −37.5 to +33.4 | 12.9 | 0.981 |
| | LVEF (%) | 50.7 | −1.7 | −18.9 to +15.4 | 6.5 | 0.923 |
| | LVM (g) | 133.7 | +7.2 | −39.7 to +54.1 | 17.2 | 0.919 |
| | RVEDV (mL) | 171.5 | +18.7 | −15.2 to +52.7 | 18.8 | 0.967 |
| | RVESV (mL) | 94.2 | +28.0 | −11.1 to +67.0 | 29.5 | 0.919 |
| | RVEF (%) | 46.6 | −10.8 | −35.4 to +13.7 | 12.7 | 0.510 |
| ACDC test (50), Library-trained nnU-Net | LVEDV (mL) | 176.6 | −18.0 | −45.3 to +9.3 | 19.5 | 0.981 |
| | LVESV (mL) | 98.6 | −5.0 | −30.4 to +20.5 | 10.5 | 0.988 |
| | LVEF (%) | 50.7 | −3.2 | −18.1 to +11.6 | 5.4 | 0.940 |
| | LVM (g) | 133.7 | +39.2 | −14.0 to +92.3 | 40.0 | 0.928 |
| | RVEDV (mL) | 171.5 | −57.3 | −148.6 to +34.1 | 57.3 | 0.738 |
| | RVESV (mL) | 94.2 | −30.2 | −83.7 to +23.4 | 30.9 | 0.849 |
| | RVEF (%) | 46.6 | −0.5 | −28.0 to +27.0 | 10.1 | 0.734 |
| M&Ms (300), Proposed method | LVEDV (mL) | 160.9 | −6.6 | −42.5 to +29.4 | 13.7 | 0.957 |
| | LVESV (mL) | 75.9 | +8.2 | −30.0 to +46.4 | 15.8 | 0.943 |
| | LVEF (%) | 56.2 | −8.0 | −28.4 to +12.4 | 9.7 | 0.758 |
| | LVM (g) | 118.3 | +41.2 | −12.7 to +95.2 | 42.1 | 0.914 |
| | RVEDV (mL) | 147.3 | +8.8 | −37.2 to +54.8 | 18.3 | 0.895 |
| | RVESV (mL) | 69.7 | +42.5 | −9.0 to +94.0 | 43.8 | 0.803 |
| | RVEF (%) | 53.8 | −25.5 | −51.5 to +0.5 | 25.8 | 0.416 |
| M&Ms (300), SAM 2 with target exemplars | LVEDV (mL) | 160.9 | +11.3 | −26.8 to +49.4 | 17.2 | 0.951 |
| | LVESV (mL) | 75.9 | +2.3 | −34.0 to +38.5 | 13.8 | 0.949 |
| | LVEF (%) | 56.2 | +0.7 | −19.5 to +20.9 | 8.0 | 0.751 |
| | LVM (g) | 118.3 | +13.6 | −29.8 to +57.0 | 19.9 | 0.926 |
| | RVEDV (mL) | 147.3 | +55.3 | −17.8 to +128.4 | 56.0 | 0.820 |
| | RVESV (mL) | 69.7 | +38.8 | −17.6 to +95.1 | 40.5 | 0.753 |
| | RVEF (%) | 53.9 | −8.2 | −40.3 to +23.9 | 14.0 | 0.308 |

| **Dataset and method** | **Clinical index** | **Mean reference value** | **Bias** | **Limits of agreement** | **MAE** | ***r*** |
| --- | --- | --- | --- | --- | --- | --- |
| M&Ms (300), Library-trained nnU-Net | LVEDV (mL) | 160.9 | −28.6 | −82.4 to +25.3 | 29.2 | 0.906 |
| | LVESV (mL) | 75.9 | −12.0 | −45.8 to +21.8 | 14.6 | 0.956 |
| | LVEF (%) | 56.2 | −7.5 | −202.0 to +186.9 | 13.7 | 0.138 |
| | LVM (g) | 118.3 | +27.5 | −36.2 to +91.1 | 36.2 | 0.850 |
| | RVEDV (mL) | 147.3 | −48.1 | −116.8 to +20.5 | 49.0 | 0.776 |
| | RVESV (mL) | 69.7 | −21.5 | −64.8 to +21.9 | 22.6 | 0.824 |
| | RVEF (%) | 53.9 | −19.4 | −641.4 to +602.6 | 30.0 | 0.036 |